\documentclass[runninghead]{llncs}

\usepackage{graphicx,times,amsmath} 
\usepackage{url}
\usepackage{amsfonts}
\usepackage{amssymb}
\usepackage{latexsym} 
\usepackage{algorithm2e}
\usepackage{color}
\usepackage{bbm}
\usepackage{booktabs}
\usepackage{subcaption}
\usepackage{hyperref}
\usepackage{booktabs}
\usepackage{tabularx}
\usepackage{array}
\usepackage{makecell}
\usepackage{longtable}
\usepackage{manyfoot}
\usepackage{multirow}
\usepackage{pdflscape}
\usepackage{rotating}

\usepackage{algpseudocode}
\usepackage{amsmath,amssymb}
\usepackage[most]{tcolorbox}

\newtcolorbox{exemplejouet}{
  colback=blue!4,
  colframe=blue!60!black,
  title=\textbf{Exemple jouet --- calibration conditionnelle à la classe},
  fonttitle=\bfseries,
  boxrule=0.6pt,
  arc=2mm,
  left=2mm,
  right=2mm,
  top=1mm,
  bottom=1mm
}

\begin{document}
\title{Localized Probabilistic Conformal Prediction in the Space of Shapley Profiles}
%
%
\author{Vincent Lemaire\inst{1} \and
Fabrice Clérot\inst{1}}
\authorrunning{V. Lemaire et al.}
%
\institute{Orange Research}
\maketitle              
\begin{abstract}
This paper presents an exploratory study: localizing the calibration of probabilistic conformal prediction in the space of Shapley explanatory profiles rather than in the raw covariate space. The probabilities estimated by the classifier define the nonconformity score, while Shapley contributions are used to measure proximity between observations and to select or weight calibration data. Three procedures localized in this explanatory space are evaluated on eighteen datasets: calibration over fixed K-medoids regions with a local guarantee conditional on the training data, an adaptive $k$-nearest-neighbor neighborhood, and continuous weighting with an exponential kernel. They are compared with global calibration, class-conditional calibration, and an exponential kernel built on the variables prepared by Khiops. Across the eighteen datasets, the global method is a robust and compact reference (smallest average set size, highest singleton rate, and coverage close to the target), particularly hard to outperform on already well-separated datasets. The localized approaches reduce the average coverage deficit and improve singleton accuracy, at the cost of generally larger prediction sets and a lower singleton rate. Finally, the comparison of the two exponential kernels shows that the Shapley geometry strengthens coverage and limits empty sets compared with supervised preprocessing of the variables alone, whereas the latter retains a slight advantage in compactness.
\end{abstract}

\section{Introduction}
\label{sec:introduction}


Conformal prediction associates each prediction with a set of classes that is
compatible with a target coverage level. In its standard form, calibration
relies on a single distribution of nonconformity scores, estimated from the
calibration set. This global approach is simple and benefits from a marginal
coverage guarantee, but it does not necessarily distinguish between situations
or subpopulations in which the distribution of nonconformity scores differs
\cite{vovk2005algorithmic,Barber2021}. To better account for this
heterogeneity, localized conformal prediction approaches select or weight
calibration observations according to their proximity to the test observation.
This proximity is generally defined in the covariate space, for example using
distances, neighborhoods, or kernel functions \cite{guan2023localized}.

The present work investigates an alternative way of defining this locality
for conformal calibration. Rather than searching for similar observations in
the raw covariate space, we propose comparing them in the space of explanatory
profiles produced by the classifier. Each observation is thus represented by
the Shapley contributions associated with the features and candidate classes.
Two observations can then be considered close when the model relies on similar
contributions to form its class probabilities, even if their original
descriptions differ.

This idea separates two roles that are usually conflated. The probabilities
predicted by the classifier are retained to define the probabilistic
nonconformity score, whereas Shapley profiles are used solely to select the
calibration observations relevant to a test point. Shapley values therefore
constitute neither an alternative nonconformity score nor merely an
explanation produced after the construction of the prediction set: they define
the geometry of local calibration.

We study three procedures based on this explanatory geometry. The first
constructs fixed regions from medoids learned on the Shapley profiles of the
training set; it enables region-wise calibration within categories defined
before the calibration data are used. The second selects, for each test
observation, an adaptive neighborhood of $k$ calibration observations that are
close in the space of Shapley profiles. The third replaces this discrete
selection with a continuous weighting of all calibration observations, using
an exponential kernel based on the Shapley distance. These last two adaptive
procedures are evaluated empirically, without claiming the exact guarantee
associated with fixed partitions.

The experiments compare these three procedures with global conformal
calibration, class-conditional calibration, and a local kernel calibration
built in the space of the variables prepared by Khiops. To isolate the effect
of the calibration strategy, all six methods use the same probabilistic
classifier, the same nonconformity score, and the same training, calibration,
and test splits.

The remainder of the paper reviews the background and related work in
Section~\ref{sec:contexte_etat_art}, then describes the proposed procedures in
Section~\ref{sec:methodes}. The experimental protocol is presented in
Section~\ref{sec:protocole}, followed by an analysis of the results in
Section~\ref{sec:resultats} and a discussion of the limitations of the
approach.

\section{Background and related work}
\label{sec:contexte_etat_art}


\subsection{Uncertainty quantification and conformal prediction}

Classification models generally produce (i) a predicted class and, in many
cases, (ii) an estimated probability distribution over classes. However, these
probabilities alone do not provide a guarantee 
regarding the reliability of predictions, for example when the model is poorly
calibrated \cite{guo2017calibration}.

Conformal prediction is a general framework for uncertainty quantification
that constructs prediction sets with coverage guarantees from a predictive
model, under an exchangeability assumption on the data
\cite{vovk2005algorithmic}. For a new observation \(X_{\mathrm{test}}\), a
class space $\mathcal{Y}$ and a risk level \(\alpha \in (0,1)\), the objective
is to construct a set of classes
$$
\Gamma_{\alpha}(X_{\mathrm{test}}) \subseteq \mathcal{Y},
$$
such that the true label \(Y_{\mathrm{test}}\) belongs to this set with
probability at least \(1-\alpha\):
\begin{equation}
\mathbb{P}
\left(
Y_{\mathrm{test}}
\in
\Gamma_{\alpha}(X_{\mathrm{test}})
\right)
\geq
1-\alpha.
\label{eq:coverage}
\end{equation}

The general principle consists in defining a nonconformity score that
quantifies the extent to which an observation--class pair \((x,y)\) is atypical
with respect to the observed data. The scores computed on the calibration set
are then used to assess, for each candidate class, its compatibility with the
calibration data and to construct the prediction set.


\subsection{Split conformal prediction}
\label{sec:split-conformal}

In its \emph{split conformal} version, also referred to as inductive conformal
prediction, the available data are divided into a training set
\(D_{\mathrm{train}}\) and a calibration set \(D_{\mathrm{cal}}\). The
predictive model is trained exclusively on \(D_{\mathrm{train}}\).
Nonconformity scores are then computed for the observations in
\(D_{\mathrm{cal}}\) and used to assess the compatibility of a new observation
with each candidate class.

This approach provides a trade-off between computational efficiency and
statistical guarantees. Under the exchangeability assumption between the
calibration observations and the new test observation (conditional on the
training set), it ensures finite-sample marginal coverage, without requiring
the model to be retrained for each new observation
\cite{lei2018distributionfree}. In classification, conformal prediction sets
can be constructed from probabilities estimated by a classifier.

For any observation \(x\) and any candidate class \(y \in \mathcal{Y}\), the
classifier provides an estimated probability
$$
\widehat{p}(y \mid x).
$$
In this work, we use the probabilistic nonconformity score:
\begin{equation}
A_{\mathrm{prob}}(x,y)
=
-\log \left(\widehat{p} (y \mid x) \right),
\label{eq:probabilistic-score}
\end{equation}
The higher the estimated probability of class \(y\), the lower the score, and
the more conforming the pair \((x,y)\) is considered to be.
The choice of the logarithmic score makes it possible to measure the specific contribution of the calibration geometry for a fixed nonconformity score.

Let
$$
D_{\mathrm{cal}}
=
\left\{
(X_i,Y_i)
\right\}_{i=1}^{n_{\mathrm{cal}}}
$$
denote the calibration set. A single score is computed for each calibration
observation, using its true class:
\begin{equation}
S_i
=
A_{\mathrm{prob}}(X_i,Y_i),
\qquad
i=1,\ldots,n_{\mathrm{cal}}.
\label{eq:calibration-scores}
\end{equation}

For a new observation \(x\) and a candidate class
\(y \in \mathcal{Y}\), the global conformal p-value is defined as:
\begin{equation}
\pi_y^{\mathrm{global}}(x)
=
\frac{
1+
\sum_{i=1}^{n_{\mathrm{cal}}}
\mathbb{I}
\left\{
S_i
\geq
A_{\mathrm{prob}}(x,y)
\right\}
}{
n_{\mathrm{cal}}+1
}.
\label{eq:global-pvalue}
\end{equation}
It measures the compatibility of the candidate score
\(A_{\mathrm{prob}}(x,y)\) with the distribution of scores observed in the
calibration set. A high p-value indicates that the nonconformity score of the
candidate pair $(x, y)$ is not unusually large relative to the calibration
scores.

The global conformal prediction set at risk level
\(\alpha \in (0,1)\) is then:
\begin{equation}
\Gamma_{\alpha}^{\mathrm{global}}(x)
=
\left\{
y \in \mathcal{Y}
:
\pi_y^{\mathrm{global}}(x) > \alpha
\right\}.
\label{eq:global-prediction-set}
\end{equation}
The inclusion rule is strict: a class whose p-value is equal to
\(\alpha\) is excluded. Under the exchangeability assumption, this rule is
consistent with the marginal coverage guarantee stated in
Equation~\eqref{eq:coverage}. A toy example of the computation is given in
Appendix \ref{jouet-split}.



\subsection{Limitations of global calibration and motivation for localization}

Standard split conformal prediction uses all calibration observations to assess the conformity of a new point. This global calibration guarantees marginal coverage, but it may conceal differences in difficulty across regions of the feature space \cite{Barber2021}. Indeed, some observations may belong to areas where the model is highly reliable, whereas others may lie in more ambiguous or less well-represented areas.

Localized conformal prediction methods aim to adapt calibration to the neighborhood of the test point. For example, the method proposed by \cite{guan2023localized} assigns greater weight to calibration scores from observations close to that point. The calibration threshold is then determined from a weighted distribution of scores. This approach therefore aims to better adapt the size of prediction sets to the local context, while retaining the marginal coverage guarantee.

Another approach consists in partitioning the observation space into groups
defined before using the calibration labels and then calibrating the scores
separately within each group. This logic is related to Mondrian conformal
predictors, which construct conformal predictions conditionally on a
predefined taxonomy or partition
\cite{vovk2005algorithmic}. The quality of localization then depends
directly on the relevance of the representation used to define the groups.
An example of this computation is given in Appendix \ref{jouet-cond}.

\subsection{Shapley values, explainability, and conformal prediction}

Shapley values are a family of interpretability methods that assign to each
feature a contribution to a model prediction. Originating from cooperative game
theory \cite{shapley1953value}, they have been adapted to the interpretation
of predictive models through SHAP methods \cite{lundberg2017unified}.

In a multiclass classification problem, contributions can be assigned for each
observation, each feature, and each candidate class. They therefore provide a
local description of how the model combines features to form its class
probabilities. For an observation $x$, this description can be represented by
an explanatory profile gathering the contributions associated with all
features and candidate classes.

Several connections between Shapley values and conformal prediction have
already been studied, but with objectives different from that pursued in this
work. Jaramillo and Smirnov \cite{JaramilloSmirnov2021} propose, for example,
using Shapley values associated with \emph{observations} as conformity scores
in an inductive conformal predictor. In this approach, Shapley values directly
enter the definition of the score used to compute conformal p-values.

From a different perspective, Johansson et al.
\cite{JohanssonSonströdMaalej2025} use SHAP to explain the outputs of a
conformal classification procedure. Their approach provides feature
attributions for the p-values associated with candidate classes, and can also
be used to interpret class inclusion, prediction sets, and derived measures of
confidence and credibility. SHAP values are then used \emph{a posteriori}, to
interpret the results of an already constructed conformal procedure.


The objective considered in this paper is different. The classifier
probabilities are retained to define the nonconformity score, whereas Shapley
profiles are used exclusively to define the geometry of local calibration. They
therefore constitute neither an alternative nonconformity score nor merely an
explanation produced after construction of the conformal set. They determine
which calibration observations are regarded as comparable to a test
observation.

Thus, two observations are considered close not necessarily because they are
similar in the raw covariate space, but because the classifier relies on
similar feature contributions to form its class probabilities. The methods
proposed below exploit this explanatory representation to construct either
fixed calibration regions or adaptive local neighborhoods.

\subsection{Operational framework: computing scores and Shapley profiles with the Khiops library}\label{sec:khiops-details}

To implement these principles in a controlled manner, the experiments rely on the selective na\"ive Bayes classifier implemented in the \textbf{Khiops} library \cite{khiops}. Khiops is a machine learning and explainable AI (XAI) solution for tabular data and multi-table databases that notably includes supervised feature preparation (discretization of numerical attributes and grouping of categorical values).

In this framework, a single probabilistic model trained on the training set $D_{\text{train}}$ fulfills two distinct roles:
\begin{itemize}
    \item \textbf{Nonconformity score:} for any observation $x$ and any candidate class $y \in \mathcal{Y}$, the classifier produces an estimated probability $\hat{p}(y \mid x)$, from which the logarithmic score $A_{\text{prob}}(x, y) = -\log(\hat{p}(y \mid x))$ is computed.
    \item \textbf{Space of Shapley profiles:} the additive structure of the na\"ive Bayes model makes it possible to compute exactly (without Monte Carlo approximation) the contribution of each feature for each candidate class \cite{lemaire2023shapley}, thus forming the explanatory profile that defines proximity between observations for local calibration.
\end{itemize}

In Section~\ref{sec:cal-khiops}, this same supervised feature preparation by Khiops is also used to build a reference kernel method in the space of recoded variables, in order to distinguish the contribution of the Shapley geometry from that of covariate preprocessing alone.

\section{Localized probabilistic conformal prediction in the space of Shapley profiles}
\label{sec:methodes}


This section presents the six conformal prediction procedures studied.
Three procedures localize calibration in the space of Shapley profiles:
a fixed-region method, a $k$-nearest-neighbor method, and an exponential
kernel method. They are compared with three reference methods: global
calibration, class-conditional calibration, and a local kernel calibration
in the space of variables recoded by the Khiops library \cite{khiops}.

All six procedures use the same probabilistic classifier, the same
nonconformity score, and the same final inclusion rule. They differ in the
way calibration scores are selected or weighted.



\subsection{First proposed method: calibration using Shapley regions}
\label{sec:regions_shapley}

The first proposed method constructs a fixed partition of the Shapley profile space using the training data only. Calibration and test observations are then assigned to one of these regions. For a given test observation, calibration is performed solely from the scores of calibration observations belonging to the same region.

\subsubsection{Shapley profiles and explanatory distance}

For an observation $x$, a class $y\in\mathcal{Y}$, and an explanatory feature $j\in\{1,\ldots,p\}$, let $\phi_{y,j}(x)$ denote the Shapley contribution of feature $j$ to the prediction associated with class $y$. The contributions associated with the $p$ features used by the classifier form the explanatory profile for class $y$:
\begin{equation}
\phi_y(x)
=
\bigl(\phi_{y,1}(x),\ldots,\phi_{y,p}(x)\bigr)
\in \mathbb{R}^{p}.
\label{eq:profil_shapley_classe}
\end{equation}

The complete Shapley profile of the observation is obtained by concatenating the profiles associated with all classes:
\begin{equation}
\Phi_{\mathrm{Shap}}(x)
=
\bigl(\phi_y(x)\bigr)_{y\in\mathcal{Y}}
\in \mathbb{R}^{|\mathcal{Y}|p}.
\label{eq:profil_shapley_complet}
\end{equation}

This representation describes how the model combines features to form its class probabilities. The proximity between two observations $x$ and $x'$ is defined by the Manhattan distance between their Shapley profiles:
\begin{equation}
d_{\mathrm{Shap}}(x,x')
=
\left\|
\Phi_{\mathrm{Shap}}(x)-\Phi_{\mathrm{Shap}}(x')
\right\|_1.
\label{eq:distance_shapley}
\end{equation}

Two observations can therefore be close in this explanatory space even though they are not necessarily close in the raw feature space. Conversely, two ``descriptively'' similar individuals may be separated if the classifier relies on different features or contributions to form its decision.

\subsubsection{Construction of regions using K-medoids}

The regions are constructed exclusively from the training set $D_{\mathrm{train}}$. For each class $y\in\mathcal{Y}$, consider the subsample:
\begin{equation}
D_{\mathrm{train},y}
=
\left\{
(x_i,Y_i)\in D_{\mathrm{train}}:Y_i=y
\right\}.
\label{eq:train_par_classe}
\end{equation}

The Shapley profiles of the observations in $D_{\mathrm{train},y}$ are clustered using the $K$-medoids algorithm. Unlike a centroid, a medoid corresponds to an observation actually present in the data \cite{kaufman1990finding}. Let
\begin{equation}
M_y
=
\left\{
m_{y,1},\ldots,m_{y,K_y}
\right\}
\label{eq:medoides_par_classe}
\end{equation}
denote the set of medoids learned for class $y$. The complete set of medoids is:
\begin{equation}
M
=
\bigcup_{y\in\mathcal{Y}} M_y.
\label{eq:medoides_globaux}
\end{equation}

Clustering is performed separately within each class to represent potentially different explanatory mechanisms across classes. However, once the medoids have been constructed, the assignment of an observation no longer depends on its true class. Each calibration or test observation is assigned to its nearest medoid:
\begin{equation}
r(x)
=
\underset{m\in M}{\operatorname{arg\,min}}
\ d_{\mathrm{Shap}}(x,m).
\label{eq:affectation_region}
\end{equation}

The function $r(\cdot)$ induces a Voronoi partition of the Shapley profile space. It is fully determined by $D_{\mathrm{train}}$, the fitted classifier, and the explanatory variables of the observation; it uses neither the calibration labels nor the true label of the test point.


\subsubsection{Region-wise conformal p-values}

For a test observation $x$, only calibration observations assigned to the same region are retained:
$$
I_{\mathrm{reg}}(x)
=
\{i \in \{1,\ldots,n_{\mathrm{cal}}\} :
r(X_i)=r(x)\}.
$$

The number of calibration observations available in this region is:
$$
n_{\mathrm{cal}}^{\mathrm{reg}}(x)
=
|I_{\mathrm{reg}}(x)|.
$$

For each candidate class $y$, the score
$A_{\mathrm{prob}}(x,y)$ is compared with the calibration scores from this region:
$$
\pi_y^{\mathrm{reg}}(x)
=
\frac{
1+\sum_{i\in I_{\mathrm{reg}}(x)}
\mathbb{I}\left\{S_i \geq A_{\mathrm{prob}}(x,y)\right\}
}{
n_{\mathrm{cal}}^{\mathrm{reg}}(x)+1
}.
$$

The resulting p-value is then used in the common rule for constructing the prediction set. Thus, the only difference from global calibration is that the comparison is restricted to scores from the test point's region.

If no calibration observation is assigned to the region of $x$, then
$n_{\mathrm{cal}}^{\mathrm{reg}}(x)=0$ and
$\pi_y^{\mathrm{reg}}(x)=1$ for every class $y$. In this case, no class is excluded and the prediction set contains all classes.


\subsection{Second proposed method: adaptive local calibration in the Shapley space}

Unlike calibration over fixed regions, the methods presented in this section define a neighborhood specific to each test observation. They use the Manhattan distance between complete Shapley profiles, defined in Equation~(\ref{eq:distance_shapley}):
$$
d_{\mathrm{Shap}}(x,x')
=
\left\|
\Phi_{\mathrm{Shap}}(x)
-
\Phi_{\mathrm{Shap}}(x')
\right\|_1.
$$

They differ only in the way calibration scores are weighted around the test observation.

\subsubsection{Shapley $k$-nearest-neighbor calibration}
\label{sec:Calibration-knn}

The first adaptive procedure selects, for each test observation $x$, the $k$ calibration observations closest according to the distance $d_{\mathrm{Shap}}$. Let $N_k(x)$ denote the set of indices of these neighbors. For each candidate class $y$, the candidate score $A_{\mathrm{prob}}(x,y)$ is compared with the nonconformity scores of the calibration observations belonging to this neighborhood:
$$
\pi_y^{\mathrm{kNN\text{-}Shap}}(x)
=
\frac{
1+
\sum_{i\in N_k(x)}
\mathbbm{1}
\left\{
S_i\geq A_{\mathrm{prob}}(x,y)
\right\}
}{
k+1
}.
$$

In all experiments, the number of neighbors is fixed to a common value $k = 100$ for all datasets, this neighborhood size being large enough to ensure the stability of conformal quantiles while remaining well below the calibration sample size $n_{\mathrm{cal}}$ of the datasets studied (see Appendix~\ref{sec:choix-k} for a sensitivity analysis of this parameter). If the calibration set contains fewer than $k$ observations, we set $k=n_{\mathrm{cal}}$ and all calibration scores are used. In this case, the procedure coincides with global calibration.

\subsubsection{Local calibration with a Shapley exponential kernel}

To avoid fixing a neighborhood size $k$, a second adaptive variant weights all calibration observations using an exponential kernel based on the Shapley distance. For a test observation $x$ and a calibration observation $X_i$, the weight is defined by:
$$
w_i^{\mathrm{Shap}}(x)
=
\exp\left(
-\frac{
d_{\mathrm{Shap}}(x,X_i)
}{
\ell_{\mathrm{Shap}}
}
\right),
$$
where $\ell_{\mathrm{Shap}}>0$ denotes a distance scale.

In the experiments, this scale is estimated exclusively on $D_{\mathrm{train}}$ as the median of the Manhattan distances between pairs of observations drawn from the training set:
$$
\ell_{\mathrm{Shap}}
=
\operatorname{median}
\left\{
d_{\mathrm{Shap}}(X_i,X_j):
X_i,X_j\in D_{\mathrm{train}},\ i\neq j
\right\}.
$$
For large datasets, this median is estimated from a sample of $200\,000$ pairs drawn with replacement (the computation is exact when the number of distinct pairs does not exceed this value), in order to avoid a quadratic computation.

The weighted local p-value associated with candidate class $y$ is then:
$$
\pi_y^{\mathrm{ker\text{-}Shap}}(x)
=
\frac{
1+
\sum_{i=1}^{n_{\mathrm{cal}}}
w_i^{\mathrm{Shap}}(x)
\mathbbm{1}
\left\{
S_i\geq A_{\mathrm{prob}}(x,y)
\right\}
}{
1+
\sum_{i=1}^{n_{\mathrm{cal}}}
w_i^{\mathrm{Shap}}(x)
}.
$$

This construction follows the logic of localized conformal prediction approaches based on weighting calibration observations according to their proximity to the test point \cite{guan2023localized}. It replaces the abrupt selection of the $k$ nearest neighbors with continuous weighting: observations close in the explanatory space contribute more to calibration, without entirely ignoring more distant observations.

As with the $k$-NN procedure, the weights depend on the test point. The method therefore does not rely on a fixed partition defined before using the calibration scores. It is studied empirically and does not claim the exact coverage guarantee associated with the fixed-region method.


\subsection{Reference methods}
\label{sec:methodes_reference}

\subsubsection{Global calibration}

The global method corresponds to the standard split-conformal procedure. For a test observation $x$ and a candidate class $y$, the candidate score is compared with all scores computed on $D_{\mathrm{cal}}$, without distinction between regions or classes:
\begin{equation}
\pi_y^{\mathrm{global}}(x)
=
\frac{
1+
\sum_{i=1}^{n_{\mathrm{cal}}}
\mathbb{I}
\left\{
S_i\geq A_{\mathrm{prob}}(x,y)
\right\}
}{
n_{\mathrm{cal}}+1
}.
\label{eq:pvalue_globale}
\end{equation}

This procedure uses a single calibration distribution for all test observations and candidate classes. It provides the main reference for assessing the value of localization in the Shapley profile space.

\subsubsection{Class-conditional calibration}

Class-conditional calibration, also referred to as \emph{label-conditional conformal prediction}, uses a fixed partition defined by the labels of the calibration observations \cite{Vovk2012}. For each candidate class $y$, define:
\begin{equation}
I_y
=
\left\{
i\in\{1,\ldots,n_{\mathrm{cal}}\}:Y_i=y
\right\},
\qquad
n_{\mathrm{cal},y}=|I_y|.
\label{eq:indices_classe}
\end{equation}

The p-value associated with the hypothesis that observation $x$ belongs to class $y$ is:
\begin{equation}
\pi_y^{\mathrm{class}}(x)
=
\frac{
1+
\sum_{i\in I_y}
\mathbb{I}
\left\{
S_i\geq A_{\mathrm{prob}}(x,y)
\right\}
}{
n_{\mathrm{cal},y}+1
}.
\label{eq:pvalue_classe}
\end{equation}



\subsubsection{Local kernel calibration in the space prepared by Khiops}
\label{sec:cal-khiops}

To assess whether the possible gains from Shapley localization stem specifically from the explanatory geometry, we introduce a reference method based on the variables prepared by Khiops (see Section \ref{sec:khiops-details}).

For each experimental repetition, a supervised recoder is learned exclusively on $D_{\mathrm{train}}$. Each numerical variable is replaced by the identifier of the discretization interval to which the observation belongs, while each categorical variable is replaced by the identifier of the group of values to which it is assigned. Let
$$
T_m(x_m)
$$
denote the recoded value of variable $m\in\{1,\ldots,M\}$ for observation $x$. This representation corresponds to the part identifiers produced by Khiops during the discretization of numerical variables \cite{boulle2004discretization} and the grouping of categorical values \cite{boulle2005categorical}.




Proximity between two observations is defined by a weighted Hamming distance, computed only over the $p$ explanatory variables retained by the classifier (those with a Shapley contribution and a nonzero weight in the model):
\begin{equation}
d_{\mathrm{prep}}(x,x')
=
\sum_{j=1}^{p}
w_j
\,\mathbbm{1}
\left\{
T_j(x_j)\neq T_j(x'_j)
\right\},
\label{eq:distance_prep}
\end{equation}
where $w_j \geq 0$ denotes the weight associated with variable $j$ in the naive Bayes classifier learned on $D_{\mathrm{train}}$.

This distance measures the sum of the weights of the classifier variables for which the two observations do not belong to the same discretization interval or the same group of values \cite{Hamming1950}. Unlike the Shapley distance, it uses neither the conditional probabilities estimated by the classifier nor the contributions to the log-odds.

As for the Shapley kernel, calibration observations are weighted by an exponential kernel:
\begin{equation}
w_i^{\mathrm{prep}}(x)
=
\exp\left(
-\frac{
d_{\mathrm{prep}}(x,X_i)
}{
\ell_{\mathrm{prep}}
}
\right),
\label{eq:noyau_prep}
\end{equation}
where the scale $\ell_{\mathrm{prep}}$ is estimated exclusively on $D_{\mathrm{train}}$ from the distances $d_{\mathrm{prep}}$ between pairs of observations of the training set:
$$
\ell_{\mathrm{prep}}^{\mathrm{med}}
=
\operatorname{median}
\left\{
d_{\mathrm{prep}}(X_i,X_j):
X_i,X_j\in D_{\mathrm{train}},\ i\neq j
\right\}.
$$
When this median is zero (or below the numerical threshold $\varepsilon$), the fallback scale is the median of the strictly positive distances observed on these pairs:
$$
\ell_{\mathrm{prep}}
=
\begin{cases}
\ell_{\mathrm{prep}}^{\mathrm{med}}, & \text{if } \ell_{\mathrm{prep}}^{\mathrm{med}} > \varepsilon, \\[6pt]
\operatorname{median}\!\left\{d_{\mathrm{prep}}(X_i,X_j) : d_{\mathrm{prep}}(X_i,X_j) > 0\right\}, & \text{otherwise,}
\end{cases}
$$
(with a final fallback to $1$ if no pair has a strictly positive distance). For large datasets, these quantities are estimated from a sample of $200\,000$ pairs drawn with replacement (or exactly when the number of distinct pairs is less than or equal to this limit).

For a candidate class $y$, the weighted local p-value is:
$$
\pi_y^{\mathrm{ker\text{-}prep}}(x)
=
\frac{
1+
\sum_{i=1}^{n_{\mathrm{cal}}}
w_i^{\mathrm{prep}}(x)
\mathbbm{1}
\left\{
S_i\geq A_{\mathrm{prob}}(x,y)
\right\}
}{
1+
\sum_{i=1}^{n_{\mathrm{cal}}}
w_i^{\mathrm{prep}}(x)
}.
$$

This method uses the same classifier, the same nonconformity score, the same calibration data, and the same kernel form as the Shapley kernel method. The difference lies exclusively in the representation used to measure proximity. The comparison between the two procedures therefore makes it possible to examine whether Shapley profiles provide information useful for localizing calibration beyond the supervised preparation of covariates already performed by Khiops.

Since the weights depend on the test observation, this procedure is adaptive and does not correspond to a fixed partition. It is therefore evaluated empirically, without an exact conformal guarantee of local coverage.

\subsection{Components common to all six methods}
\label{sec:elements_communs}

\subsubsection{Data splitting and probabilistic classifier}

Each dataset is stratified into three disjoint sets: a training set $D_{\mathrm{train}}$, a calibration set $D_{\mathrm{cal}}$, and a test set $D_{\mathrm{test}}$. The classifier is trained only on $D_{\mathrm{train}}$. The calibration data are used to compute conformal p-values, whereas the test data are reserved for the final evaluation.

The experiments rely on the weighted selective naive Bayes classifier of the Khiops library. For any observation $x$ and any candidate class $y\in\mathcal{Y}$, it provides an estimated probability: $\widehat p(y\mid x)$.
This classifier is selected because it provides both class probabilities and exact Shapley-type explanatory contributions \cite{lemaire2023shapley}. The probabilities are used to assess nonconformity, whereas Shapley contributions define the explanatory geometry used in the three methods localized in the Shapley space. In future work, however, the principle proposed in this article could be applied to any probabilistic classifier associated with a method for computing explanatory profiles.


\subsubsection{Probabilistic nonconformity score}

The nonconformity score\footnote{In practice, we use $A_{\mathrm{prob}}(x,y)
= -\log \left( \max\{ \widehat p(y\mid x),\varepsilon \}
\right)$, where $\varepsilon>0$ is a very small numerical constant that prevents computing the logarithm of zero.} is identical for the six procedures. For an observation $x$ and a candidate class $y\in\mathcal{Y}$, it is defined as:
\begin{equation}
A_{\mathrm{prob}}(x,y)
=
-\log
\left(
\widehat p(y\mid x)
\right),
\label{eq:score_probabiliste}
\end{equation}

A high probability for the candidate class produces a low score and therefore corresponds to an observation that is more conforming with that class. Conversely, a low estimated probability produces a high score.

For each calibration observation $(X_i,Y_i)$, a single score is computed using its true class:
\begin{equation}
S_i
=
A_{\mathrm{prob}}(X_i,Y_i).
\label{eq:scores_calibration}
\end{equation}

The procedures then differ in how the scores $S_i$ are used to compare the candidate score $A_{\mathrm{prob}}(x,y)$: all scores for the global method, scores from class $y$ for the class-conditional method, scores from the test point's fixed region for the Shapley-region method, scores from its Shapley neighbors for the $k$-NN method, or all calibration scores weighted by an exponential kernel in the Shapley space or in the space prepared by Khiops.

\subsubsection{Construction of prediction sets}

For a method $m \in \{
\mathrm{global},
\mathrm{class},
\mathrm{reg\text{-}Shap},\\
\mathrm{kNN\text{-}Shap},
\mathrm{ker\text{-}Shap},
\mathrm{ker\text{-}prep}
\},$ 
let $\pi_y^m(x)$ denote the p-value associated with candidate class $y$. The prediction set at risk level $\alpha$ is defined by:
$$
\Gamma_\alpha^m(x)
=
\left\{
y\in\mathcal{Y}:
\pi_y^m(x)>\alpha
\right\}.
$$

The inclusion rule is strict: a class whose p-value is exactly equal to $\alpha$ is excluded. As $\alpha$ increases, the inclusion criterion becomes more stringent, and prediction sets decrease in size or remain unchanged:
$$
\alpha_1<\alpha_2
\quad\Longrightarrow\quad
\Gamma_{\alpha_2}^m(x)
\subseteq
\Gamma_{\alpha_1}^m(x).
$$

\subsection{Coverage guarantees and limitations}
\label{sec:garanties}

The guarantees depend on how calibration observations are selected. They rely on the exchangeability assumption for calibration and test observations, conditional on the classifier trained on $D_{\mathrm{train}}$.

The global method satisfies the standard marginal coverage guarantee of split conformal prediction:
\begin{equation}
\mathbb{P}
\left(
Y_{\mathrm{test}}
\in
\Gamma_\alpha^{\mathrm{global}}(X_{\mathrm{test}})
\right)
\geq
1-\alpha.
\label{eq:garantie_globale}
\end{equation}

The class-conditional method provides a coverage guarantee within every class having positive probability:
\begin{equation}
\mathbb{P}
\left(
Y_{\mathrm{test}}
\in
\Gamma_\alpha^{\mathrm{class}}(X_{\mathrm{test}})
\ \middle|\
Y_{\mathrm{test}}=y
\right)
\geq
1-\alpha.
\label{eq:garantie_classe}
\end{equation}

For the Shapley-region method, the classifier, Shapley profiles, medoids, and assignment function $r(\cdot)$ are constructed from $D_{\mathrm{train}}$ before using the labels and scores of the calibration set. Conditional on $D_{\mathrm{train}}$, the regions therefore constitute fixed categories, in the spirit of Mondrian inductive conformal predictors \cite{Vovk2012}.
The Shapley-region method consequently satisfies a coverage guarantee in every region $g$ having positive probability:
\begin{equation}
\mathbb{P}
\left(
Y_{\mathrm{test}}
\in
\Gamma_\alpha^{\mathrm{reg}}(X_{\mathrm{test}})
\ \middle|\
r(X_{\mathrm{test}})=g,\,
D_{\mathrm{train}}
\right)
\geq
1-\alpha.
\label{eq:garantie_region}
\end{equation}

This property also implies a marginal coverage guarantee:
\begin{equation}
\mathbb{P}
\left(
Y_{\mathrm{test}}
\in
\Gamma_\alpha^{\mathrm{reg}}(X_{\mathrm{test}})
\right)
\geq
1-\alpha.
\label{eq:garantie_region_marginale}
\end{equation}

The regional guarantee is not a conditional guarantee for every possible value of the covariates. It applies only to the fixed regions induced by medoids in the Shapley profile space. Its practical quality also depends on local calibration sample sizes. In a region containing $m$ calibration observations, the smallest attainable p-value is $\frac{1}{m+1}$. Small regions therefore produce more discrete p-values and may lead to more conservative prediction sets. A region with no calibration observations returns the full set of classes.

Finally, the Shapley $k$-NN procedure does not rely on a fixed partition: the calibration neighborhood is redefined for each test observation. The exact conformal guarantee obtained for fixed categories therefore does not directly apply to this method. It is considered an empirical local procedure, whose coverage and efficiency must be evaluated experimentally in comparison with the global, class-conditional, and Shapley-region procedures.

The two exponential kernel methods, in the Shapley space and in the space prepared by Khiops, also rely on weights that depend on the test point. They therefore do not correspond to a fixed partition of the calibration observations. They are considered adaptive localized procedures, whose coverage and efficiency are evaluated empirically. The comparison between the two kernels aims to distinguish the potential contribution of the Shapley explanatory geometry from that of the supervised preparation of covariates alone.

\section{Experimental protocol and evaluation criteria}
\label{sec:protocole}








\subsection{Experimental configuration}
\label{sec:experimental_configuration}

For each dataset, the experiments are repeated $30$ times using distinct random stratified splits. At each repetition, the observations are divided into three disjoint sets: $60\,\%$ for training the classifier, $20\,\%$ for conformal calibration, and $20\,\%$ for final evaluation. This split corresponds to the inductive conformal prediction, or \emph{split conformal prediction}, framework, in which model training and score calibration are performed on distinct data \cite{vovk2005algorithmic,lei2018distributionfree}.

The number of medoids is selected separately within each class from $\small \mathcal{K}=\{1,\ldots,10\}$. Selection is based on the average silhouette score, introduced by \cite{rousseeuw1987silhouettes} as an indicator of cluster compactness and separation. A partition with multiple medoids is retained only if its best silhouette score is greater than or equal to the threshold of 0.25.

Otherwise, a single medoid is retained for the class under consideration. Clusters are obtained using the $K$-medoids algorithm, which relies on prototypes corresponding to actual observations \cite{kaufman1990finding}. The implementation uses \texttt{FasterPAM}, with a maximum of $200$ iterations, and the Manhattan distance between flattened Shapley profiles. When a single medoid is retained ($K=1$), the exact medoid (the observation minimizing the sum of Manhattan distances to the other profiles of the class) is computed directly, without using \texttt{FasterPAM}.

To limit the fragmentation of calibration regions, the number of medoids is also capped at $K_{\mathrm{abs}}=10$ and constrained by a target local sample size: $m_{\min}=100$. This choice is consistent with the study of risk levels as low as $\alpha=0.01$. 

%


\subsection{Datasets}
\label{sec:datasets}

The experiments are conducted on eighteen tabular classification datasets, mainly drawn from the \emph{UCI Machine Learning Repository} \cite{lichman2013uci}. These datasets, presented in Table~\ref{tab:datasets_description}, are listed alphabetically and cover a variety of configurations in terms of sample size, number of features, feature types, and number of classes. The collection includes binary and multiclass problems with exclusively numerical, exclusively categorical, or mixed features.

For each repetition, the data are stratified into three disjoint subsets: $60\%$ for classifier training, $20\%$ for conformal calibration, and $20\%$ for final evaluation. The counts reported in the table correspond to the nominal sizes obtained from this split; slight differences may arise due to rounding induced by class stratification.

Numerical features include continuous variables and discrete quantitative variables treated as numerical by the classifier. Categorical features include nominal variables. In particular, the Adult, Credit, and Mushroom datasets contain categorical features, whereas the other datasets are mainly, if not exclusively, composed of numerical features.

\begin{table*}[!ht]
\centering
\small
\caption{Characteristics of the eighteen datasets used in the experiments. The ``Train'', ``Cal.'', and ``Test'' columns indicate the nominal sample sizes associated with the stratified $60\%/20\%/20\%$ split.}
\label{tab:datasets_description}

\begin{tabular}{lrrrrrrr}
\toprule
\textbf{Dataset}
&
\textbf{Observations}
&
\textbf{Train}
&
\textbf{Cal.}
&
\textbf{Test}
&
\textbf{Num}
&
\textbf{Cat}
&
\textbf{Classes}
\\
\midrule

Adult
& 48\,842
& 29\,305
& 9\,768
& 9\,769
& 6
& 8
& 2
\\

Banknote
& 1\,372
& 823
& 274
& 275
& 4
& 0
& 2
\\

Credit
& 30\,000
& 18\,000
& 6\,000
& 6\,000
& 14
& 9
& 2
\\

DryBean
& 13\,611
& 8\,167
& 2\,722
& 2\,722
& 16
& 0
& 7
\\

Electrical
& 10\,000
& 6\,000
& 2\,000
& 2\,000
& 12
& 0
& 2
\\

HTRU2
& 17\,898
& 10\,739
& 3\,580
& 3\,579
& 8
& 0
& 2
\\

Letter
& 20\,000
& 12\,000
& 4\,000
& 4\,000
& 16
& 0
& 26
\\

Magic
& 19\,020
& 11\,412
& 3\,804
& 3\,804
& 10
& 0
& 2
\\

Mushroom
& 8\,124
& 4\,874
& 1\,625
& 1\,625
& 0
& 22
& 2
\\

PenDigits
& 10\,992
& 6\,595
& 2\,198
& 2\,199
& 16
& 0
& 10
\\

Phoneme
& 5\,404
& 3\,242
& 1\,081
& 1\,081
& 5
& 0
& 2
\\

Rice
& 3\,810
& 2\,286
& 762
& 762
& 7
& 0
& 2
\\

Segmentation
& 2\,310
& 1\,386
& 462
& 462
& 19
& 0
& 7
\\

Sensorless
& 58\,509
& 35\,105
& 11\,702
& 11\,702
& 48
& 0
& 11
\\

Spambase
& 4\,601
& 2\,761
& 920
& 920
& 57
& 0
& 2
\\

Vehicle
& 846
& 508
& 169
& 169
& 18
& 0
& 4
\\

Wall
& 5\,456
& 3\,274
& 1\,091
& 1\,091
& 24
& 0
& 4
\\

Waveform
& 5\,000
& 3\,000
& 1\,000
& 1\,000
& 40
& 0
& 3
\\

\bottomrule
\end{tabular}
\end{table*}

The datasets thus cover a broad range of situations. The smallest datasets, such as Vehicle, Banknote, and Segmentation, make it possible to study the behavior of the procedures when calibration sets are limited. Conversely, Adult, Credit, Letter, Magic, and Sensorless allow the methods to be evaluated in settings with larger data volumes.

Binary problems account for a substantial part of the selection, including Adult, Banknote, Credit, Electrical, HTRU2, Magic, Mushroom, Phoneme, Rice, and Spambase. The Letter, PenDigits, Segmentation, Sensorless, and DryBean datasets enable the evaluation of the methods in multiclass settings, with up to $26$, $10$, $7$, $11$, and $7$ classes, respectively. In particular, Letter is the dataset with the largest number of candidate classes; it makes it possible to study the behavior of conformal sets when the classification task is more fine-grained.

This diversity makes it possible to evaluate global conformal calibration and localized procedures in the Shapley profile space on problems with heterogeneous complexity. It also enables the study of the trade-off between the granularity of localization, the sample sizes available for local calibration, empirical coverage, and prediction set size.


\subsection{Performance evaluation metrics}
\label{sec:performance_indicators}

The performance of conformal prediction methods is evaluated on the test set $\mathcal{D}_{\mathrm{test}}$. For each test observation $X_i$, the procedure returns a prediction set $\Gamma_{\alpha}(X_i) \subseteq \mathcal{Y}$, constructed at risk level $\alpha$.

\subsubsection{Coverage and average coverage deficit}

For each risk level $\alpha$, empirical coverage is the proportion of test observations whose true class belongs to the prediction set:
$$
\widehat{\mathrm{Cov}}_{r,\alpha}
=
\frac{1}{n_{\mathrm{test}}}
\sum_{i=1}^{n_{\mathrm{test}}}
\mathbb{I}\left\{Y_i \in \Gamma_{\alpha}(X_i)\right\},
$$
where $r$ denotes an experimental repetition.

The theoretical objective of conformal prediction is coverage of at least $1-\alpha$. To summarize potential deviations from this objective, we use the coverage deficit:
$$
\mathrm{UnderCov}_{r,\alpha}
=
\max\left(0,\; 1-\alpha-\widehat{\mathrm{Cov}}_{r,\alpha}\right).
$$

This metric measures empirical undercoverage only. It is zero when the observed coverage reaches or exceeds the nominal level, and increases when the procedure covers the true class less frequently than expected. Overcoverage is not penalized; it should therefore be interpreted jointly with the average size of prediction sets.



\subsubsection{Average prediction set size}

The efficiency of conformal sets is evaluated using their average size:
$$
\widehat{\mathrm{Size}}_{\alpha}
=
\frac{1}{n_{\mathrm{test}}}
\sum_{i=1}^{n_{\mathrm{test}}}
\left|
\Gamma_{\alpha}(X_i)
\right|.
$$
At comparable coverage, a smaller average size is preferable because it corresponds to a more informative prediction. In a multiclass classification problem, a set of size one corresponds to a point prediction, whereas a set containing multiple classes expresses greater uncertainty.


\subsubsection{Singleton rate and conditional accuracy}

The singleton rate measures the proportion of test observations for which the prediction set contains exactly one class:
$$
\widehat{\mathrm{SingletonRate}}_{\alpha}
=
\frac{1}{n_{\mathrm{test}}}
\sum_{i=1}^{n_{\mathrm{test}}}
\mathbb{I}
\left\{
\left|
\Gamma_{\alpha}(X_i)
\right|
=
1
\right\}.
$$

A high singleton rate indicates that the procedure frequently returns a unique decision, which may therefore be directly actionable in a classification application. However, a singleton is useful only if it actually contains the true class. Conditional accuracy among singletons is therefore also reported:
$$
\widehat{\mathrm{Acc}}_{\mathrm{singleton},\alpha}
=
\frac{
\sum_{i=1}^{n_{\mathrm{test}}}
\mathbb{I}
\left\{
\left|
\Gamma_{\alpha}(X_i)
\right|
=
1
\right\}
\mathbb{I}
\left\{
Y_i
\in
\Gamma_{\alpha}(X_i)
\right\}
}{
\sum_{i=1}^{n_{\mathrm{test}}}
\mathbb{I}
\left\{
\left|
\Gamma_{\alpha}(X_i)
\right|
=
1
\right\}
}.
$$

This metric is defined only when at least one singleton is produced at the risk level considered. When no singleton is observed, the denominator is zero; conditional accuracy is then undefined and recorded as a missing value. It should not be replaced by zero: the absence of singletons does not mean that singleton predictions would have been incorrect, but rather that no prediction of this type was produced.


\subsubsection{Empty-set rate}

The empty-set rate is defined by:
$$
\widehat{\mathrm{EmptyRate}}_{\alpha}
=
\frac{1}{n_{\mathrm{test}}}
\sum_{i=1}^{n_{\mathrm{test}}}
\mathbb{I}
\left\{
\left|
\Gamma_{\alpha}(X_i)
\right| = 0
\right\}.
$$
An empty set means that no candidate class is deemed sufficiently conforming at the risk level considered. Although a small empty-set rate may be observed as the level $\alpha$ increases, this situation is generally undesirable in an operational application. This metric is therefore needed to complement the interpretation of average set size and coverage. An example of its calculation is provided in Appendix~\ref{exemple-singleton}.




\subsection{Classifier used and motivation for its choice}

The experiments rely on the weighted selective naive Bayes classifier of the Khiops library \cite{khiops}. This classifier is trained exclusively on the training set \(D_{\mathrm{train}}\). For any observation \(x\) and any candidate class \(y \in \mathcal{Y}\), it provides an estimated probability:
$$
\widehat{p}(y \mid x).
$$
These probabilities are used identically across the six compared procedures in the probabilistic nonconformity score:
$$
A_{\mathrm{prob}}(x,y)
=
-\log\left(\max\{\widehat{p}(y \mid x),\varepsilon\}\right).
$$

The choice of a naive Bayes classifier is not intended to claim that it is superior to other families of predictive models. It serves a methodological objective: to isolate the effect of localizing calibration in an explanatory space. The six procedures---global, class-conditional, Shapley-region, Shapley $k$-nearest-neighbor, and exponential kernel (Shapley space and prepared variables)---therefore use the same classifier, the same training/calibration/test splits, the same estimated probabilities, and the same nonconformity score. They differ only in the subset (or weighting) of calibration scores used to assess the conformity of a candidate class.


This property is important for the present work. The proximity used for localized calibration is not defined in the raw covariate space, nor solely in the space of predicted probabilities. It is defined in the space of the classifier's explanatory contributions. Two observations can therefore be considered close when they rely on similar decision mechanisms from the model's perspective, even if their raw values differ. Conversely, two observations close in the covariate space may receive different explanatory profiles if the model relies on features differently to form its decision.

The weighted selective naive Bayes framework also offers a practical advantage: it directly provides the two representations required by our comparative study, namely the supervised preparation of variables (identifiers of discretized or grouped parts) and the exact Shapley explanatory contributions, derived from the additive structure of the model without Monte Carlo approximation \cite{lemaire2023shapley}. Whereas the representation prepared by Khiops remains directly tied to the partitioning of covariates---two individuals close in the original space often being close, or even identical, in it---Shapley profiles organize observations according to class-wise contributions to the log-odds. This dual exact availability is particularly useful in our protocol, which requires computing these representations on the training, calibration, and test sets for thirty repetitions, eighteen datasets, and several risk levels. The log-odds representation and the associated explanatory geometry are studied in greater detail in \cite{lemaire2026logoddsshapleyvaluesexplanatory}.

The results should therefore be interpreted as a controlled evaluation of the relevance of conformal localization in the Shapley profile space induced by this classifier. They do not demonstrate that the observed conclusions automatically generalize to every family of models. Extending the approach to other probabilistic classifiers associated with compatible attribution methods is an important direction for assessing its robustness and generality.


\section{Results}
\label{sec:resultats}

The complete detailed results (means and standard deviations aggregated over risk levels $\alpha \in [0.01, 0.10]$ and over $30$ repetitions for the $18$ datasets and the $6$ methods) are reported in the appendix (see the summary table in Appendix \ref{ann:resultats-details}). We present below the analysis of overall performance, the reading of average trajectories, and the examination of behaviors specific to certain datasets.

\subsection{Robustness of global calibration and the demands of the baseline}
\label{subsec:baseline-globale}

A first major finding of this study is the strength of the global conformal prediction method (\emph{Global}) across the $18$ datasets, reflecting the intrinsic quality of the underlying classifier. Averaged over all thresholds $\alpha$, the global method achieves an empirical coverage of $0.9465$, a singleton accuracy of $0.9504$, the highest singleton rate ($0.7510$), and the smallest average set size ($1.3862$).

\begin{figure}[htbp]
    \centering
    \begin{subfigure}[b]{0.49\textwidth}
        \centering
        \includegraphics[width=\textwidth]{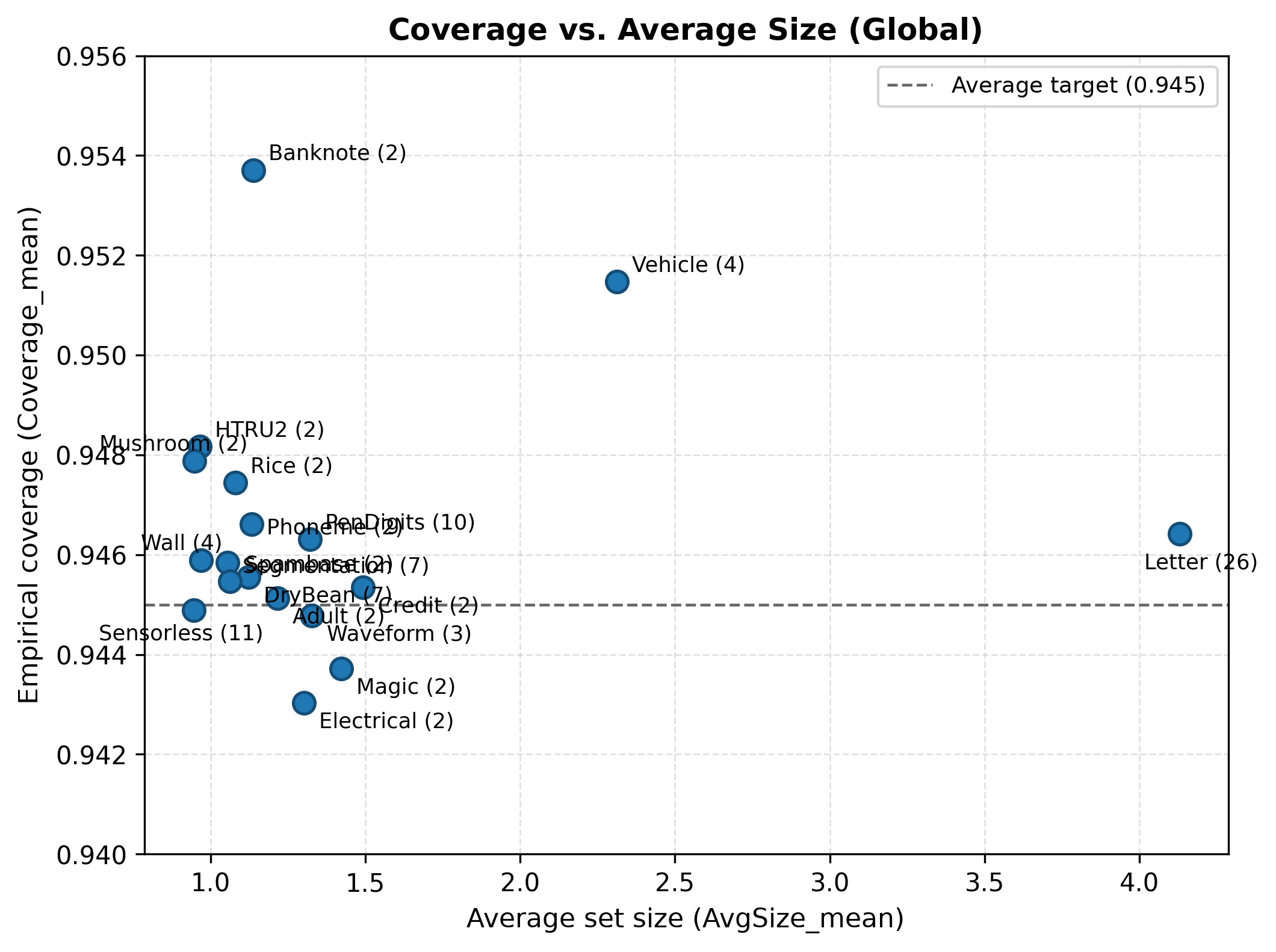}
        \caption{Coverage vs. average size}
        \label{fig:glob-cov-size}
    \end{subfigure}
    \hfill
    \begin{subfigure}[b]{0.49\textwidth}
        \centering
        \includegraphics[width=\textwidth]{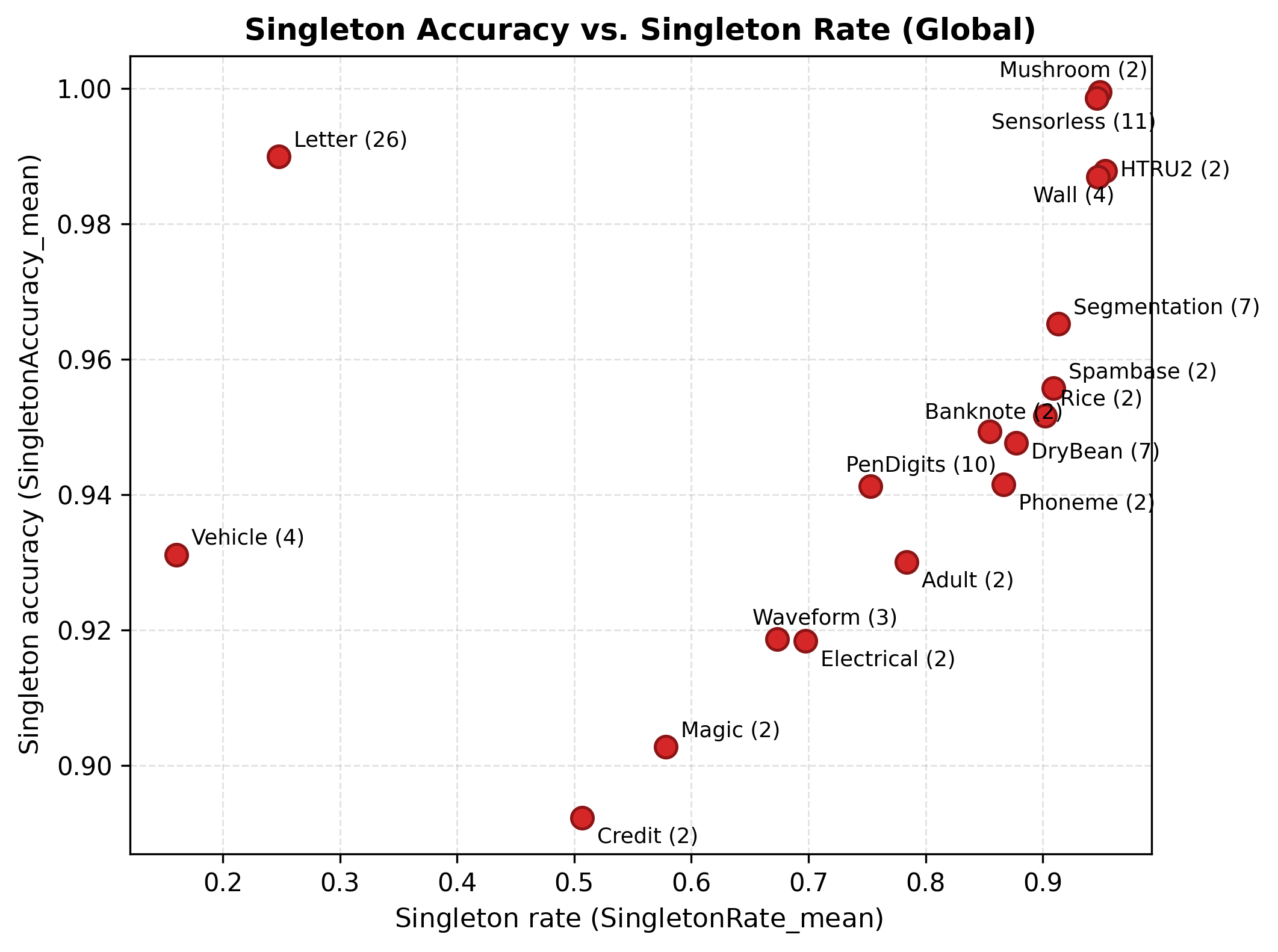}
        \caption{Accuracy vs. singleton rate}
        \label{fig:glob-sacc-srate}
    \end{subfigure}
    \caption{Summary by dataset (name and number of classes in parentheses) for the global method, averaged over all values of $\alpha$.}
    \label{fig:glob-side-by-side}
\end{figure}

Figure~\ref{fig:glob-cov-size} shows that the global method maintains a very stable empirical coverage around the average target ($0.945$) across the $18$ datasets, while keeping a compact average set size (close to $1$ to $1.5$ on most datasets). Only \emph{Letter} ($26$ classes, average size of about $4.13$) and \emph{Vehicle} ($4$ classes, about $2.31$) produce markedly larger sets because of stronger ambiguity between classes.

Figure~\ref{fig:glob-sacc-srate} highlights the trade-off between the singleton rate and the associated accuracy: weakly ambiguous datasets such as \emph{Mushroom} ($2$), \emph{Sensorless} ($11$), \emph{HTRU2} ($2$), and \emph{Wall} ($4$) combine a high singleton rate (about $0.95$) with an accuracy above $0.985$, whereas \emph{Letter} ($26$) retains a very high accuracy ($0.990$) but produces singletons in only about $25\,\%$ of cases. Conversely, noisier or more overlapping datasets such as \emph{Credit} ($2$) and \emph{Magic} ($2$) display a more moderate singleton accuracy (around $0.89$--$0.90$) for intermediate singleton rates.

On datasets that are already well separated or weakly ambiguous, such as \emph{Mushroom} ($\widehat{\mathrm{SingletonRate}}=0.9484$, $\widehat{\mathrm{Acc}}_{\mathrm{singleton}}= 0.9994$) or \emph{Sensorless} ($\widehat{\mathrm{SingletonRate}}= 0.9463$, $\widehat{\mathrm{Acc}}_{\mathrm{singleton}}= 0.9985$), global calibration is a particularly hard reference to outperform. In these regimes and for the experiments conducted in this paper, local or conditional methods bring at best marginal variations and may even slightly degrade set compactness or the singleton rate.

Nevertheless, the good scores of the classifier alone do not make the conformal approach superfluous: a standard classifier produces raw scores without an explicit risk-level guarantee or an abstention/enlargement mechanism in case of ambiguity, whereas conformal calibration makes it possible to control coverage and adjust set size according to $\alpha$.

\subsection{Overall results: reading the average trajectories}
\label{subsec:resultats-globaux}

\begin{figure*}[htbp]
    \centering
    \begin{subfigure}[t]{0.49\textwidth}
        \centering
        \includegraphics[width=\textwidth]{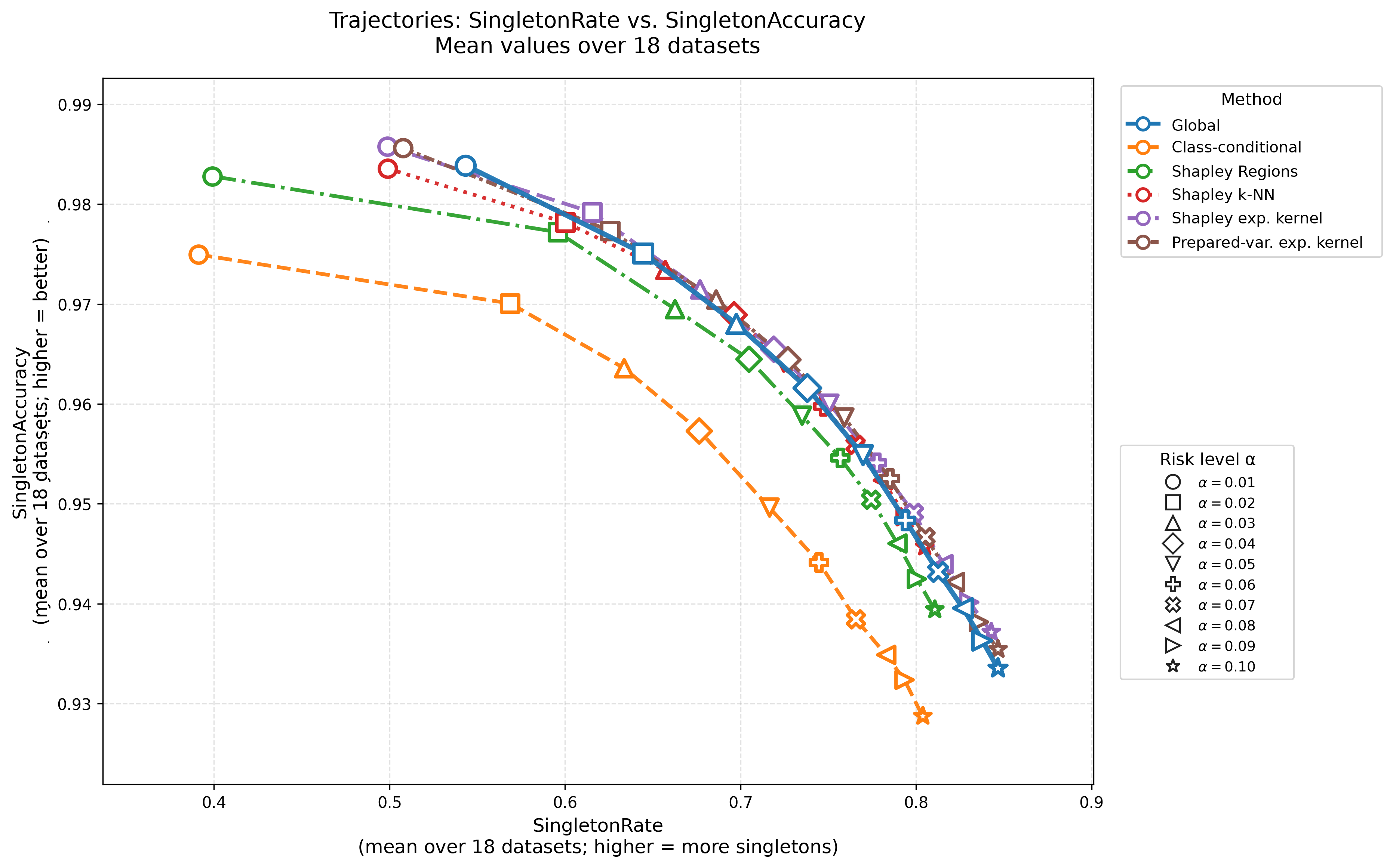}
        \caption{Raw trajectories of the singleton rate and singleton accuracy as a function of $\alpha$.}
        \label{fig:traj-srate-sacc-brut}
    \end{subfigure}
    \hfill
    \begin{subfigure}[t]{0.49\textwidth}
        \centering
        \includegraphics[width=\textwidth]{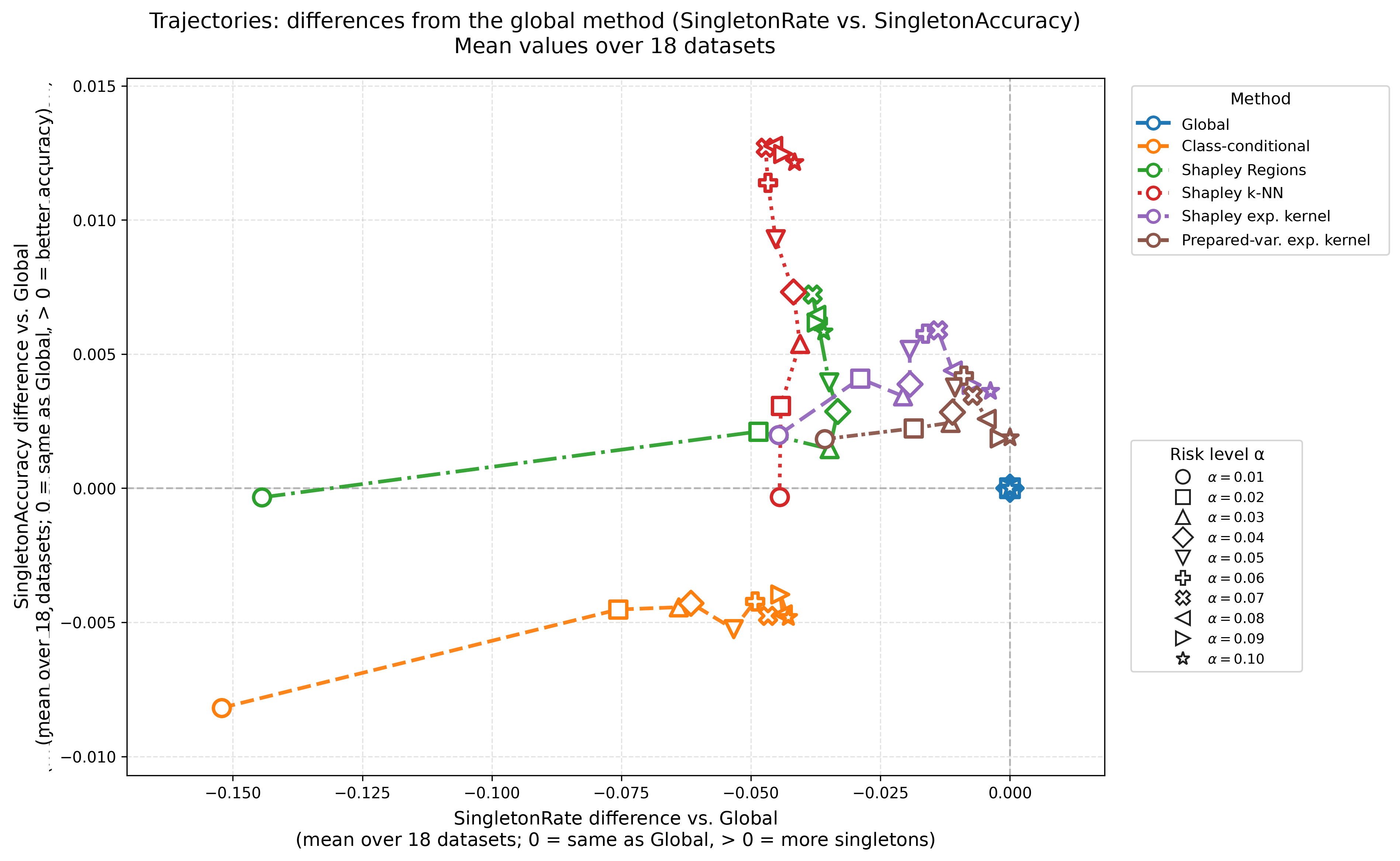}
        \caption{Differences relative to the global method in singleton rate and singleton accuracy for each value of $\alpha$.}
        \label{fig:traj-diff-global-srate-sacc}
    \end{subfigure}
    \caption{Evolution of the singleton rate and accuracy over the $18$ datasets: absolute values and differences relative to global calibration.}
    \label{fig:singleton-rate-accuracy-cote-a-cote}
\end{figure*}

The joint analysis of the four trajectory figures averaged over the $18$ datasets (see Figures~\ref{fig:cov-vs-taille-cote-a-cote} and~\ref{fig:singleton-rate-accuracy-cote-a-cote}) reveals clear trade-offs between coverage, set size, singleton rate, and singleton accuracy as $\alpha$ varies from $0.01$ to $0.10$:

\begin{figure*}[htbp]
    \centering
    \begin{subfigure}[t]{0.49\textwidth}
        \centering
        \includegraphics[width=\textwidth]{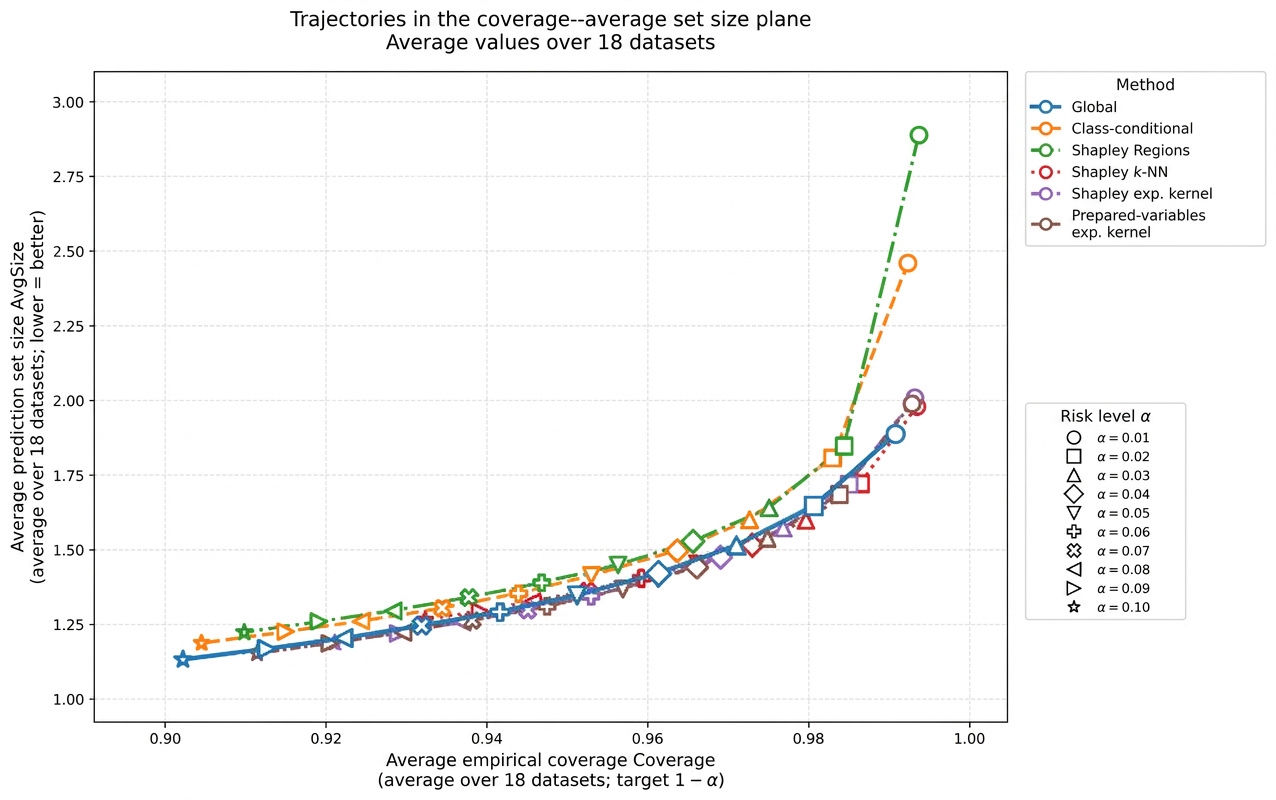}
        \caption{Trajectories of the average empirical coverage as a function of the average set size as $\alpha$ varies from $0.01$ to $0.10$.}
        \label{fig:traj-cov-avgsize}
    \end{subfigure}
    \hfill
    \begin{subfigure}[t]{0.49\textwidth}
        \centering
        \includegraphics[width=\textwidth]{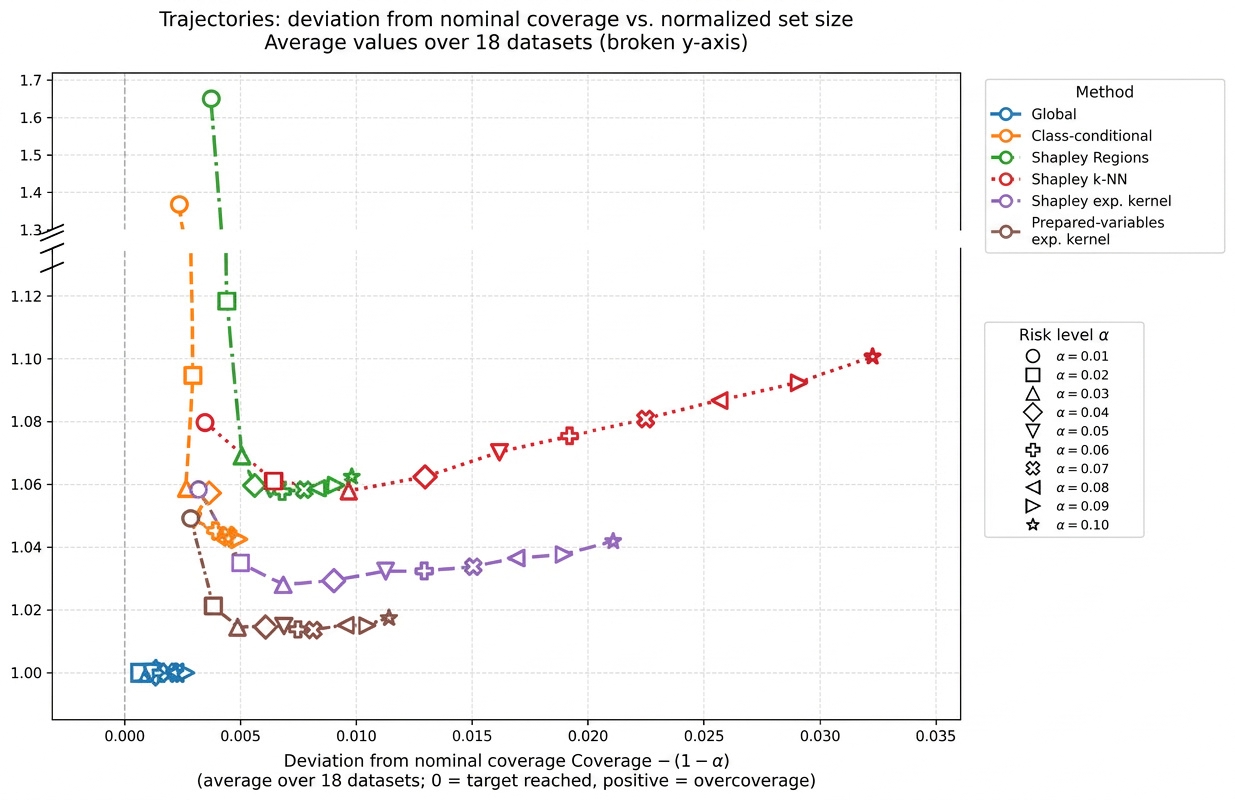}
        \caption{Deviation from nominal coverage $\text{Coverage} - (1-\alpha)$ as a function of normalized set size (broken $y$-axis).}
        \label{fig:traj-covgap-normsize}
    \end{subfigure}
    \caption{Trade-off between empirical coverage and prediction set compactness, averaged over the $18$ datasets for the $6$ methods.}
    \label{fig:cov-vs-taille-cote-a-cote}
\end{figure*}

\begin{itemize}
    \item \textbf{Coverage vs. average set size:} the Global method offers a regular, weakly dispersed trade-off between coverage and prediction set size, forming a clear curve (close to a Pareto frontier between coverage and prediction set size) rather than noisy or unstable behavior. At $\alpha = 0.01$, its \texttt{AvgSize} remains contained around $1.9$, whereas \emph{Shapley Regions} (about $2.9$) and \emph{Class-conditional} (about $2.5$) produce markedly larger sets. The exponential kernel approaches (\emph{Shapley exp. kernel} and \emph{Prepared-variables exp. kernel}) remain very close to the global method in set size.\\

    \item \textbf{Deviation from nominal coverage $\text{Coverage} - (1-\alpha)$:} the \emph{Global} method maintains a near-zero deviation (around $0.000$ to $0.002$) over the entire range of $\alpha$, attesting to faithful marginal calibration. Conversely, \emph{Shapley k-NN} and the exponential kernels exhibit increasing overcoverage as $\alpha$ increases (up to about $+0.032$ for \emph{Shapley k-NN} and $+0.021$ for \emph{Shapley exp. kernel} at $\alpha = 0.10$).\\

    \item \textbf{\texttt{SingletonRate} vs. \texttt{SingletonAccuracy} trade-off:} the \emph{Global} method and the exponential kernels form the upper envelope in terms of \texttt{SingletonRate} (reaching about $0.85$ at $\alpha = 0.10$), whereas \emph{Class-conditional} is consistently behind in singleton accuracy for a given rate.\\

    \item \textbf{Differences relative to the global method:} the difference plot (\texttt{SingletonRate} and \texttt{SingletonAccuracy} relative to \emph{Global}) shows that most local variants reduce the singleton rate on average (for example $-0.0634$ for \emph{Class-conditional}, $-0.0482$ for \emph{Shapley Regions}, $-0.0441$ for \emph{Shapley k-NN}), but may gain in singleton accuracy: \emph{Shapley k-NN} improves \texttt{SingletonAccuracy} by about $+0.005$ to $+0.013$ (and $+0.0099$ on average over the $18$ datasets), whereas \emph{Shapley exp. kernel} and \emph{Prepared-variables exp. kernel} offer an intermediate trade-off very close to \emph{Global}.
\end{itemize}

\subsection{More detailed results: dataset-level behaviors}
\label{subsec:resultats-par-jeu}

The average over the $18$ datasets smooths out contrasting behaviors that appear at the level of individual datasets:

\begin{itemize}
    \item \textbf{Local gains in singleton accuracy:} \emph{Shapley k-NN} outperforms the global method on $13$ out of $18$ datasets in \texttt{SingletonAccuracy}, with the most marked positive gaps on \emph{Adult} ($0.9568$ versus $0.9300$, i.e., $+0.0267$), \emph{PenDigits} ($0.9664$ versus $0.9412$, i.e., $+0.0252$), and \emph{Phoneme} ($0.9628$ versus $0.9415$, i.e., $+0.0214$). On \emph{Phoneme}, \emph{Shapley Regions} ($0.9670$, $+0.0255$) and \emph{Class-conditional} ($0.9620$, $+0.0205$) also improve singleton accuracy relative to \emph{Global}, at the cost of a decrease in \texttt{SingletonRate} (respectively $-0.1383$ and $-0.1309$).\\

    \item \textbf{Limits of class-conditional calibration:} on \emph{Credit}, \emph{Class-conditional} drops sharply in both \texttt{SingletonRate} ($0.2909$ versus $0.5070$ for \emph{Global}, i.e., $-0.2161$) and \texttt{SingletonAccuracy} ($0.8101$ versus $0.8923$, i.e., $-0.0821$), while increasing \texttt{AvgSize} ($1.7091$ versus $1.4930$). A marked drop in \texttt{SingletonAccuracy} also appears on \emph{HTRU2} ($0.9529$ versus $0.9878$, i.e., $-0.0349$).\\

    \item \textbf{Special case of \emph{Letter} (strong multiclass ambiguity):} \emph{Letter} exhibits the highest average set sizes across all methods (from $4.1294$ for \emph{Global} to $5.1632$ for \emph{Shapley Regions}) and low singleton rates. It is nevertheless one of the few datasets where \emph{Shapley k-NN} ($0.4279$, i.e., $+0.1799$) and \emph{Shapley Regions} ($0.3869$, i.e., $+0.1389$) produce markedly more singletons than \emph{Global} ($0.2480$), with a slight decrease in \texttt{SingletonAccuracy} ($0.9778$ and $0.9705$ versus $0.9899$).\\

    \item \textbf{Segmentation and other intermediate datasets:} on \emph{Segmentation}, \emph{Shapley Regions} ($0.9778$, $+0.0126$) and \emph{Shapley k-NN} ($0.9747$, $+0.0095$) improve singleton accuracy while reducing the singleton rate (respectively $-0.1740$ and $-0.0619$ relative to $0.9129$).
\end{itemize}


\subsection{Analysis of empty sets}
\label{sec:resultats-ensembles-vides}

The empty-set rate measures the proportion of test observations for which no candidate class is retained at risk level $\alpha$. Across the $18$ datasets (averages over $\alpha \in [0.01, 0.10]$ and over the $30$ repetitions), this indicator remains low for all procedures, while showing clear contrasts between methods:\\
\begin{itemize}
    \item \textbf{Differences between methods:} the \emph{Shapley exp. kernel} method has the lowest average empty-set rate ($0.0076$), followed by \emph{Shapley k-NN} ($0.0095$) and the \emph{Prepared-variables exp. kernel} ($0.0106$). Conversely, \emph{Class-conditional} ($0.0132$), \emph{Global} ($0.0135$), and especially \emph{Shapley Regions} ($0.0171$) display higher average rates, the latter possibly being favored by the discretization of p-values in small calibration regions \cite{Barber2021}.\\

    \item \textbf{Concentration on weakly ambiguous datasets:} empty sets are concentrated mainly on very well separated datasets where calibration scores are low and where the inclusion threshold becomes more selective as $\alpha$ increases (notably \emph{Sensorless}, \emph{Mushroom}, and \emph{Wall}, with for example an average rate of $0.0537$, $0.0516$, and $0.0414$ for \emph{Global}, versus $0.0467$, $0.0326$, and $0.0297$ for the \emph{Shapley exp. kernel}). In contrast, it is zero or nearly zero on more ambiguous or noisier datasets such as \emph{Letter}, \emph{Vehicle}, \emph{Credit}, \emph{Magic}, and \emph{Waveform}.
\end{itemize}

\subsection{Comparison of the two exponential kernel methods}
\label{sec:resultats-noyaux}

To assess the specific contribution of the explanatory geometry relative to supervised discretization/grouping of covariates alone, we compare here the \emph{local calibration with a Shapley exponential kernel} and the \emph{local kernel calibration in the space prepared by Khiops}, which share the same classifier, the same nonconformity score, and the same exponential kernel formulation, but differ in the distance space used ($d_{\mathrm{Shap}}$ in the Shapley profile space versus the weighted Hamming distance $d_{\mathrm{prep}}$ on the classifier variables prepared by Khiops).\\

On average over the $18$ datasets, the two approaches produce similar but distinct behaviors:\\
\begin{itemize}
    \item \textbf{Coverage and undercoverage:} the \emph{Shapley exp. kernel} obtains a higher average empirical coverage ($0.9570$ versus $0.9522$ for the \emph{Prepared-variables exp. kernel}, i.e., an average gain of $+0.0049$, higher on $16$ out of $18$ datasets) and further reduces the average coverage deficit \texttt{UnderCov} ($0.0008$ versus $0.0012$).\\

    \item \textbf{Compactness and singletons:} in return, the \emph{Prepared-variables exp. kernel} retains a slightly more compact average set size ($1.4161$ versus $1.4490$, more compact on $16$ out of $18$ datasets) and a slightly higher singleton rate ($0.7400$ versus $0.7325$, higher on $12$ out of $18$ datasets), whereas the \emph{Shapley exp. kernel} has a slightly higher average singleton accuracy ($0.9546$ versus $0.9531$, higher on $11$ out of $18$ datasets) and a lower empty-set rate ($0.0076$ versus $0.0106$).
\end{itemize}

Thus, localization in the Shapley profile space tends to strengthen coverage and limit undercoverage relative to the prepared space alone, whereas the prepared representation remains slightly more economical in average set size.

{\bf Note:} When the kernel bandwidth is set by the median heuristic \cite{garreau2018large} (as in this paper), the resulting scale tends to produce relatively wide kernels that overlap strongly, which may smooth out local differences between representations or distributions. A promising direction would be to systematically evaluate the \emph{Centered Kernel Alignment} \cite{kornblith2019similarity} between these kernels while varying the bandwidth, on the one hand globally (over a grid of scales around the median, from the local regime to the global regime) and, on the other hand, locally via bandwidths adapted to the density or local neighborhood of the points \cite{zelnikmanor2004selftuning,berry2016variable}. Such a multi-scale analysis would make it possible to verify whether the similarity observed at the median reflects a genuine structural alignment or an overlap effect induced by the observation scale.

\section{Conclusion and perspectives}
\label{sec:conclusion}

This paper explored the localization of probabilistic conformal prediction in the space of Shapley explanatory profiles, separating the probabilistic nonconformity score from the proximity measure used to select or weight calibration observations. Three procedures based on this explanatory geometry (calibration over fixed K-medoids regions, an adaptive $k$-nearest-neighbor neighborhood, and continuous weighting with an exponential kernel) were evaluated on eighteen datasets and compared with global calibration, class-conditional calibration, and a kernel calibration in the space of the variables prepared by Khiops.

The experiments reveal a structuring trade-off between global calibration and calibration localized in the explanatory space. The global method is a robust and particularly economical reference, obtaining on average the smallest set size ($1.3862$) and the highest singleton rate ($0.7510$), notably when the classes are already well separated. Conversely, the localized approaches reduce the average coverage deficit \texttt{UnderCov}, with a marked advantage for \emph{Shapley k-NN} ($0.0005$ on average versus $0.0028$ for the global method) and a higher average singleton accuracy ($0.9603$), at the cost of generally larger prediction sets and a lower singleton rate. Shapley-region calibration offers a fixed, interpretable partition associated with local guarantees, while the comparison between the two exponential kernels shows that the Shapley geometry strengthens coverage and limits empty sets relative to the supervised preparation of variables alone, at the expense of a slight loss of compactness.

The work proposed in this paper is above all exploratory: it lays first foundations and opens several research directions. Several perspectives emerge: extending this approach to other families of probabilistic classifiers and attribution methods, studying adaptive nonconformity scores \cite{romano2020classification,angelopoulos2021uncertainty}, and analyzing more finely the choice of localization parameters (neighborhood size, bandwidth, or number of regions) according to the risk level $\alpha$ and the data structure.

\bibliographystyle{splncs04}
\bibliography{biblio}

@inproceedings{kornblith2019similarity,
  author    = {Kornblith, Simon and Norouzi, Mohammad and Lee, Honglak and Hinton, Geoffrey},
  title     = {Similarity of Neural Network Representations Revisited},
  booktitle = {Proceedings of the 36th International Conference on Machine Learning},
  series    = {Proceedings of Machine Learning Research},
  volume    = {97},
  pages     = {3519--3529},
  year      = {2019},
  publisher = {PMLR},
  url       = {https://proceedings.mlr.press/v97/kornblith19a.html}
}

@article{garreau2018large,
  author  = {Garreau, Damien and Jitkrittum, Wittawat and Kanagawa, Heishiro},
  title   = {Large Sample Analysis of the Median Heuristic},
  journal = {arXiv preprint arXiv:1707.07269},
  year    = {2018},
  url     = {https://arxiv.org/abs/1707.07269}
}

@inproceedings{zelnikmanor2004selftuning,
  author    = {Zelnik-Manor, Lihi and Perona, Pietro},
  title     = {Self-Tuning Spectral Clustering},
  booktitle = {Advances in Neural Information Processing Systems},
  volume    = {17},
  year      = {2004},
  url       = {https://proceedings.neurips.cc/paper/2004/hash/40173ea48d9567f1f393b20c855bb40b-Abstract.html}
}

@article{berry2016variable,
  author  = {Berry, Tyrus and Harlim, John},
  title   = {Variable Bandwidth Diffusion Kernels},
  journal = {Applied and Computational Harmonic Analysis},
  volume  = {40},
  number  = {1},
  pages   = {68--96},
  year    = {2016}
}

@article{Hamming1950,
  author  = {Hamming, Richard W.},
  title   = {Error Detecting and Error Correcting Codes},
  journal = {Bell System Technical Journal},
  volume  = {29},
  number  = {2},
  pages   = {147--160},
  year    = {1950},
  doi     = {10.1002/j.1538-7305.1950.tb00463.x}
}

@InProceedings{JohanssonSonströdMaalej2025,
  author    = {Johansson, Ulf and S{\"o}nstr{\"o}d, Cecilia
               and Maalej, Aicha},
  title     = {Explaining Set-Valued Predictions:
               {SHAP} Analysis for Conformal Classification},
  booktitle = {Proceedings of the Fourteenth Symposium on Conformal and
               Probabilistic Prediction with Applications},
  year      = {2025},
  editor    = {Nguyen, Khuong An and Luo, Zhiyuan and Papadopoulos, Harris
               and L{\"o}fstr{\"o}m, Tuwe and Carlsson, Lars
               and Bostr{\"o}m, Henrik},
  volume    = {266},
  series    = {Proceedings of Machine Learning Research},
  pages     = {359--378},
  publisher = {PMLR}
}

@InProceedings{JaramilloSmirnov2021,
  author    = {Jaramillo, William Lopez and Smirnov, Evgueni},
  title     = {Shapley-Value Based Inductive Conformal Prediction},
  booktitle = {Proceedings of the Tenth Symposium on Conformal and
               Probabilistic Prediction and Applications},
  year      = {2021},
  editor    = {Carlsson, Lars and Luo, Zhiyuan and Cherubin, Giovanni
               and An Nguyen, Khuong},
  volume    = {152},
  series    = {Proceedings of Machine Learning Research},
  pages     = {52--71},
  publisher = {PMLR}
}

@article{Barber2021,
  author  = {Barber, Rina Foygel and Cand{\`e}s, Emmanuel J. and
             Ramdas, Aaditya and Tibshirani, Ryan J.},
  title   = {The Limits of Distribution-Free Conditional Predictive Inference},
  journal = {Information and Inference: A Journal of the IMA},
  volume  = {10},
  number  = {2},
  pages   = {455--482},
  year    = {2021},
  doi     = {10.1093/imaiai/iaaa017}
}

@inproceedings{Vovk2012,
  author    = {Vovk, Vladimir},
  title     = {Conditional Validity of Inductive Conformal Predictors},
  booktitle = {Proceedings of the Asian Conference on Machine Learning},
  volume    = {25},
  pages     = {475--490},
  year      = {2012}
}

@inproceedings{guo2017calibration,
  author    = {Guo, Chuan and Pleiss, Geoff and Sun, Yu and Weinberger, Kilian Q.},
  title     = {On Calibration of Modern Neural Networks},
  booktitle = {Proceedings of the 34th International Conference on Machine Learning},
  series    = {Proceedings of Machine Learning Research},
  volume    = {70},
  pages     = {1321--1330},
  year      = {2017},
  publisher = {PMLR}
}

@misc{lemaire2026logoddsshapleyvaluesexplanatory,
      title={From Log-Odds to Shapley Values: An Explanatory Geometry for the Weighted Naive Bayes Classifier}, 
      author={Vincent Lemaire and Fabrice Clérot},
      year={2026},
      eprint={2610.10642},
      archivePrefix={arXiv},
      primaryClass={stat.ML},
      url={https://arxiv.org/abs/2610.10642}, 
}

@book{vovk2005algorithmic,
  author    = {Vladimir Vovk and Alexander Gammerman and Glenn Shafer},
  title     = {Algorithmic Learning in a Random World},
  publisher = {Springer},
  address   = {New York, NY, USA},
  year      = {2005},
  doi       = {10.1007/b106715}
}

@article{lei2018distributionfree,
  author  = {Jing Lei and Max G'Sell and Alessandro Rinaldo and
             Ryan J. Tibshirani and Larry Wasserman},
  title   = {Distribution-Free Predictive Inference for Regression},
  journal = {Journal of the American Statistical Association},
  volume  = {113},
  number  = {523},
  pages   = {1094--1111},
  year    = {2018},
  doi     = {10.1080/01621459.2017.1307116}
}

@article{guan2023localized,
  author  = {Leying Guan},
  title   = {Localized Conformal Prediction: A Generalized Inference
             Framework for Conformal Prediction},
  journal = {Biometrika},
  volume  = {110},
  number  = {1},
  pages   = {33--50},
  year    = {2023},
  doi     = {10.1093/biomet/asac040}
}

@inproceedings{romano2020classification,
  author    = {Yaniv Romano and Matteo Sesia and Emmanuel J. Cand{\`e}s},
  title     = {Classification with Valid and Adaptive Coverage},
  booktitle = {Advances in Neural Information Processing Systems},
  volume    = {33},
  pages     = {3581--3591},
  year      = {2020}
}

@inproceedings{lundberg2017unified,
  author    = {Scott M. Lundberg and Su-In Lee},
  title     = {A Unified Approach to Interpreting Model Predictions},
  booktitle = {Advances in Neural Information Processing Systems},
  volume    = {30},
  pages     = {4765--4774},
  year      = {2017}
}

@incollection{shapley1953value,
  author    = {Lloyd S. Shapley},
  title     = {A Value for {$n$}-Person Games},
  booktitle = {Contributions to the Theory of Games {II}},
  editor    = {Harold W. Kuhn and Albert W. Tucker},
  publisher = {Princeton University Press},
  address   = {Princeton, NJ, USA},
  volume    = {28},
  pages     = {307--317},
  year      = {1953}
}

@book{kaufman1990finding,
  author    = {Leonard Kaufman and Peter J. Rousseeuw},
  title     = {Finding Groups in Data: An Introduction to Cluster Analysis},
  publisher = {John Wiley \& Sons},
  address   = {New York, NY, USA},
  year      = {1990},
  doi       = {10.1002/9780470316801}
}

@article{rousseeuw1987silhouettes,
  author  = {Peter J. Rousseeuw},
  title   = {Silhouettes: A Graphical Aid to the Interpretation and
             Validation of Cluster Analysis},
  journal = {Journal of Computational and Applied Mathematics},
  volume  = {20},
  pages   = {53--65},
  year    = {1987},
  doi     = {10.1016/0377-0427(87)90125-7}
}

@inproceedings{angelopoulos2021uncertainty,
  author    = {Angelopoulos, Anastasios N. and Bates, Stephen and Malik, Jitendra and Jordan, Michael I.},
  title     = {Uncertainty Sets for Image Classifiers Using Conformal Prediction},
  booktitle = {International Conference on Learning Representations},
  year      = {2021}
}

@article{boulle2004discretization,
  author  = {Marc Boull{\'e}},
  title   = {Khiops: A Statistical Discretization Method of Continuous Attributes},
  journal = {Machine Learning},
  volume  = {55},
  number  = {1},
  pages   = {53--69},
  year    = {2004}
}

@article{boulle2005categorical,
  author  = {Marc Boull{\'e}},
  title   = {A Bayes Optimal Approach for Partitioning the Values of Categorical Attributes},
  journal = {Journal of Machine Learning Research},
  volume  = {6},
  number  = {49},
  pages   = {1431--1452},
  year    = {2005}
}

@inproceedings{lemaire2023shapley,
  author    = {Vincent Lemaire and Fabrice Cl{\'e}rot and Marc Boull{\'e}},
  title     = {An Efficient Shapley Value Computation for the Naive Bayes Classifier},
  booktitle = {ECML PKDD Workshop on Advances in Interpretable Machine Learning
               and Artificial Intelligence},
  year      = {2023}
}

@article{lichman2013uci,
  author  = {Moshe Lichman},
  title   = {UCI Machine Learning Repository},
  year    = {2013},
  note    = {University of California, Irvine, School of Information and Computer Sciences}
}

@inproceedings{khiops,
    author    = {Marc Boull{\'e} and Nicolas Voisine and Bruno Guerraz and Carine Hue and Felipe Olmos and Vladimir Popescu and St{\'e}phane Gouache and St{\'e}phane Bouget and Alexis Bondu and Luc Aur{\'e}lien Gauthier and Yassine Nair Benrekia and Fabrice Cl{\'e}rot and Vincent Lemaire},
    title     = {Khiops: An End-to-End, Frugal {AutoML} and {XAI} Machine Learning Solution for Large, Multi-Table Databases},
    booktitle = {Proceedings of the Conference on Artificial Intelligence for Defense (CAID)},
    year      = {2025},
    month     = {November},
    address   = {Rennes, France},
    url       = {https://caid-conference.eu}
}

\newpage

\appendix

\appendix

\section{Toy Example - Split Conformal Prediction}
\label{jouet-split}

\begin{tcolorbox}[
  breakable,
  colback=black!3,
  colframe=black!60,
  title=\textbf{Toy example},
  fonttitle=\bfseries,
  boxrule=0.5pt,
  arc=1mm,
  before skip=8pt,
  after skip=8pt
]
{\small Consider a three-class classification problem:
$$
\mathcal{Y}
=
\{A,B,C\}.
$$
After training the classifier on \(D_{\mathrm{train}}\), suppose that the
nonconformity scores associated with the true classes of nine calibration
observations are:
$$
(0.03,\;0.05,\;0.08,\;0.12,\;0.18,\;0.25,\;0.30,\;0.41,\;0.55).
$$
Thus, \(n_{\mathrm{cal}}=9\).

Now consider a new observation \(x_{\mathrm{test}}\) for which the classifier
provides the probabilities:
$$
\widehat{p}(A \mid x_{\mathrm{test}})
=
0.80,
\qquad
\widehat{p}(B \mid x_{\mathrm{test}})
=
0.15,
\qquad
\widehat{p}(C \mid x_{\mathrm{test}})
=
0.05.
$$
Ignoring the effect of \(\varepsilon\), the candidate scores obtained from
Equation~\eqref{eq:probabilistic-score} are approximately:
$$
A_{\mathrm{prob}}(x_{\mathrm{test}},A)
=
-\log(0.80)
\simeq
0.22,
$$
$$
A_{\mathrm{prob}}(x_{\mathrm{test}},B)
=
-\log(0.15)
\simeq
1.90,
$$
and
$$
A_{\mathrm{prob}}(x_{\mathrm{test}},C)
=
-\log(0.05)
\simeq
3.00.
$$

For candidate class \(A\), four calibration scores are greater than or equal
to \(0.22\), namely:
$$
0.25,\;0.30,\;0.41,\;0.55.
$$
For candidate classes \(B\) and \(C\), no calibration score is greater than or
equal to the candidate scores \(1.90\) and \(3.00\). The global conformal
p-values are therefore:
$$
\pi_A^{\mathrm{global}}(x_{\mathrm{test}})
=
\frac{1+4}{9+1}
=
0.50,
$$
and
$$
\pi_B^{\mathrm{global}}(x_{\mathrm{test}})
=
\pi_C^{\mathrm{global}}(x_{\mathrm{test}})
=
\frac{1+0}{9+1}
=
0.10.
$$

For a risk level \(\alpha=0.10\), and using the strict inclusion rule
\(\pi_y^{\mathrm{global}}(x)>\alpha\), only class \(A\) is retained:
$$
\Gamma_{0.10}^{\mathrm{global}}(x_{\mathrm{test}})
=
\{A\}.
$$

This example illustrates that the procedure does not simply retain the most
probable class. It retains classes whose score appears sufficiently compatible
with the scores observed in the calibration data. Depending on the difficulty
of the observation, the prediction set may contain several classes, a single
class, or, for high values of \(\alpha\), may possibly be empty.
}
\end{tcolorbox}

\section{Toy Example - Class-Conditional Calibration}
\label{jouet-cond}

\begin{tcolorbox}[
  breakable,
  colback=black!3,
  colframe=black!60,
  title=\textbf{Toy Example - Class-Conditional Calibration},
  fonttitle=\bfseries,
  boxrule=0.4pt,
  arc=1mm,
  before skip=7pt,
  after skip=7pt
]
{\small Class-conditional calibration relies on a fixed partition of calibration observations according to their true labels. It follows the principle of conditional inductive conformal predictors \cite{Vovk2012}. Consider the same three-class problem as in Appendix~\ref{jouet-split}:
$$
\mathcal{Y}=\{A,B,C\}.
$$

Suppose that the nine calibration observations are equally distributed across the three classes, with the following nonconformity scores:

$$
\begin{array}{c|c}
\text{True class} & \text{Calibration scores} \\
\hline
A & (0.03,\;0.18,\;0.30) \\
B & (0.05,\;0.22,\;0.41) \\
C & (0.08,\;0.12,\;0.55)
\end{array}
$$

For a test observation $x_{\mathrm{test}}$, suppose that the classifier provides:
$$
\widehat{p}(A\mid x_{\mathrm{test}})=0.80,
\qquad
\widehat{p}(B\mid x_{\mathrm{test}})=0.15,
\qquad
\widehat{p}(C\mid x_{\mathrm{test}})=0.05.
$$

The candidate scores are then:
$
A_{\mathrm{prob}}(x_{\mathrm{test}},A)
=
-\log(0.80)
\simeq 0.22,
$
$
A_{\mathrm{prob}}(x_{\mathrm{test}},B)
=
-\log(0.15)
\simeq 1.90,
$
and
$
A_{\mathrm{prob}}(x_{\mathrm{test}},C)
=
-\log(0.05)
\simeq 3.00.
$\\

Under the hypothesis $Y=A$, the candidate score is compared only with the calibration scores associated with class $A$. Only one score, $0.30$, is greater than or equal to $0.22$. The p-value is therefore:
$$
\pi_A^{\mathrm{ClassCond.}}(x_{\mathrm{test}})
=
\frac{1+1}{3+1}
=
0.50.
$$

Under the hypothesis $Y=B$, none of the calibration scores from class $B$ is greater than or equal to $1.90$:
$$
\pi_B^{\mathrm{ClassCond.}}(x_{\mathrm{test}})
=
\frac{1+0}{3+1}
=
0.25.
$$

Likewise, under the hypothesis $Y=C$, none of the calibration scores from class $C$ is greater than or equal to $3.00$:
$$
\pi_C^{\mathrm{ClassCond.}}(x_{\mathrm{test}})
=
\frac{1+0}{3+1}
=
0.25.
$$

For a risk level $\alpha=0.25$, with the strict inclusion rule
$$
\pi_y^{\mathrm{ClassCond.}}(x_{\mathrm{test}})>\alpha,
$$
only class $A$ is retained:
$$
\Gamma_{0.25}^{\mathrm{ClassCond.}}(x_{\mathrm{test}})
=
\{A\}.
$$

This example shows that each candidate class is compared only with the calibration scores of observations belonging to that class. With three calibration observations per class, the smallest attainable p-value is: $\frac{1}{3+1}=0.25.$
}
\end{tcolorbox}


\section{Controlling the Number of Medoids}

The number of medoids $K_y$ is selected separately within each class using the average silhouette score \cite{rousseeuw1987silhouettes}. To avoid excessive fragmentation of the explanatory space, candidate values are capped according to the expected calibration sample size.

Let $n_{\mathrm{train},y}$ denote the number of observations of class $y$ in $D_{\mathrm{train}}$, $n_{\mathrm{train}}$ the size of the training set, and $n_{\mathrm{cal}}$ the size of the calibration set. The expected calibration sample size for class $y$ is estimated as:
\begin{equation}
\widehat n_{\mathrm{cal},y}
=
n_{\mathrm{cal}}
\frac{n_{\mathrm{train},y}}{n_{\mathrm{train}}}.
\label{eq:effectif_calibration_attendu}
\end{equation}

For a target local sample size $m_{\min}$ and an absolute cap $K_{\mathrm{abs}}$, the maximum admissible number of medoids is:
\begin{equation}
K_y^{\max}
=
\max\left\{
1,\
\min\left(
K_{\mathrm{abs}},
\left\lfloor
\frac{\widehat n_{\mathrm{cal},y}}{m_{\min}}
\right\rfloor,
n_{\mathrm{train},y}
\right)
\right\}.
\label{eq:borne_medoides}
\end{equation}

The silhouette score is evaluated over the admissible values of $K_y$. If no partition with at least two medoids exceeds the selected silhouette threshold, a single medoid is retained for the class under consideration\footnote{This mechanism preventively limits the number of regions, but does not guarantee a minimum number of calibration observations in each final region. Indeed, the regions result from assignment to the globally nearest medoid, and their sample sizes must therefore be checked a posteriori.}.


\section{Example of Conditional Singleton Accuracy Calculation}
\label{exemple-singleton}

Consider a repetition with $n_{\mathrm{test}}=100$ observations.
At a risk level of $\alpha=0.02$, a method may return only sets containing
multiple classes. In this case,
$$
n_{\mathrm{singleton},0.02}=0,
\qquad
\widehat{\mathrm{SingletonRate}}_{0.02}=0,
$$
and conditional singleton accuracy is undefined. It is therefore recorded as a
missing value. Conversely, if, at $\alpha=0.08$, the method produces $20$
singletons, $19$ of which contain the true class, then:
$$
\widehat{\mathrm{SingletonRate}}_{0.08}
=
\frac{20}{100}
=
0.20,
\qquad
\widehat{\mathrm{Acc}}_{\mathrm{singleton},0.08}
=
\frac{19}{20}
=
0.95.
$$

To summarize conditional accuracy across all risk levels, accuracies are not
averaged uniformly over values of $\alpha$. Indeed, an accuracy calculated from
a few singletons should not receive the same weight as an accuracy calculated
from several hundred singletons. For each repetition $r$, the metric is
therefore aggregated by weighting each risk level by its number of singletons:
$$
\widehat{\mathrm{Acc}}_{\mathrm{singleton},r}
=
\frac{
\sum_{\alpha \in \mathcal{A}}
n_{\mathrm{singleton},r,\alpha}
\,
\widehat{\mathrm{Acc}}_{\mathrm{singleton},r,\alpha}
}{
\sum_{\alpha \in \mathcal{A}}
n_{\mathrm{singleton},r,\alpha}
},
$$
where $n_{\mathrm{singleton},r,\alpha}$ denotes the number of singletons
produced at repetition $r$ and risk level $\alpha$.

For example, suppose that a procedure produces two incorrect singletons at
$\alpha=0.06$, followed by $500$ singletons, $490$ of which are correct, at
$\alpha=0.10$. An unweighted average of the two accuracies would yield:
$$
\frac{0/2 + 490/500}{2}
=
0.49.
$$
This value is poorly representative because it assigns the same weight to the
two risk levels despite their very different numbers of singletons. In
contrast, the weighted aggregation yields:
$$
\frac{0 + 490}{2 + 500}
\simeq
0.976,
$$
which corresponds to the accuracy observed across all $502$ produced
singletons.

If a method produces no singleton at any value of $\alpha$ during a
repetition, conditional singleton accuracy remains undefined for that
repetition. During the final aggregation across repetitions, missing values are
excluded from the calculation of the mean and standard deviation.


\section{Detailed Results by Dataset}
\label{ann:resultats-details}

This appendix presents detailed results for the six methods on each of the eighteen datasets. The values are aggregated over risk levels
$\alpha \in \{0.01,\ldots,0.10\}$ and summarized by their mean and standard deviation over the thirty experimental repetitions.

The reported metrics are:
\begin{itemize}
    \item the average empirical coverage deficit (\textit{UnderCov});
    \item the average prediction set size (\textit{AvgSize});
    \item the singleton rate (\textit{SingletonRate});
    \item conditional singleton accuracy (\textit{SingletonAccuracy});
    \item the empty-set rate (\textit{EmptyRate}).
\end{itemize}

A lower value is preferred for \textit{UnderCov}, \textit{AvgSize}, and \textit{EmptyRate}. A higher value is preferred for \textit{SingletonRate} and \textit{SingletonAccuracy}. These metrics should be interpreted jointly: a reduction in undercoverage may come at the cost of larger prediction sets or a lower frequency of singletons.

\begingroup
\fontsize{7}{7}\selectfont
\begin{landscape}
\begin{longtable}{llcccccc}
\caption{Summary of performance aggregated over risk levels $\alpha\in\{0.01,\ldots,0.10\}$ for all datasets. Values are means and standard deviations computed over the experimental repetitions.} \label{tab:all_datasets_shapley_local_cp_summary} \\
\toprule
Dataset & Method & $\mathrm{Coverage}$ & $\mathrm{UnderCov}$ & $\mathrm{AvgSize}$ & $\mathrm{SingletonRate}$ & $\mathrm{SingletonAccuracy}$ & $\mathrm{EmptyRate}$ \\
\midrule
\endfirsthead

\caption[]{Summary of performance aggregated over risk levels $\alpha\in\{0.01,\ldots,0.10\}$ for all datasets. Values are means and standard deviations computed over the experimental repetitions.} \\
\toprule
Dataset & Method & $\mathrm{Coverage}$ & $\mathrm{UnderCov}$ & $\mathrm{AvgSize}$ & $\mathrm{SingletonRate}$ & $\mathrm{SingletonAccuracy}$ & $\mathrm{EmptyRate}$ \\
\midrule
\endhead

\midrule
\multicolumn{8}{r}{Continued on next page} \\
\midrule
\endfoot

\bottomrule
\endlastfoot

Adult & Global & 0.9451 $\pm$ 0.0032 & 0.0014 $\pm$ 0.0016 & 1.216 $\pm$ 0.007 & 78.37\% $\pm$ 0.74\% & 93.00\% $\pm$ 0.35\% & 0.000 $\pm$ 0.000 \\
Adult & Class-conditional & 0.9445 $\pm$ 0.0037 & 0.0018 $\pm$ 0.0025 & 1.293 $\pm$ 0.012 & 70.72\% $\pm$ 1.19\% & 92.16\% $\pm$ 0.44\% & 0.000 $\pm$ 0.000 \\
Adult & Shapley Regions & 0.9455 $\pm$ 0.0038 & 0.0014 $\pm$ 0.0019 & 1.254 $\pm$ 0.008 & 71.13\% $\pm$ 0.66\% & 94.76\% $\pm$ 0.31\% & 0.017 $\pm$ 0.002 \\
Adult & Shapley k-NN & 0.9660 $\pm$ 0.0026 & 0.0000 $\pm$ 0.0000 & 1.336 $\pm$ 0.008 & 65.22\% $\pm$ 0.74\% & 95.68\% $\pm$ 0.33\% & 0.006 $\pm$ 0.001 \\
Adult & Shapley exp. kernel & 0.9569 $\pm$ 0.0027 & 0.0000 $\pm$ 0.0001 & 1.254 $\pm$ 0.007 & 74.62\% $\pm$ 0.66\% & 94.22\% $\pm$ 0.33\% & 0.000 $\pm$ 0.000 \\
Adult & Prepared-variables exp. kernel & 0.9505 $\pm$ 0.0029 & 0.0002 $\pm$ 0.0005 & 1.232 $\pm$ 0.007 & 76.81\% $\pm$ 0.68\% & 93.56\% $\pm$ 0.33\% & 0.000 $\pm$ 0.000 \\
\midrule

Banknote & Global & 0.9537 $\pm$ 0.0157 & 0.0042 $\pm$ 0.0069 & 1.140 $\pm$ 0.045 & 85.48\% $\pm$ 4.18\% & 94.93\% $\pm$ 1.55\% & 0.003 $\pm$ 0.005 \\
Banknote & Class-conditional & 0.9595 $\pm$ 0.0130 & 0.0018 $\pm$ 0.0033 & 1.156 $\pm$ 0.046 & 84.04\% $\pm$ 4.29\% & 95.43\% $\pm$ 1.39\% & 0.002 $\pm$ 0.003 \\
Banknote & Shapley Regions & 0.9575 $\pm$ 0.0137 & 0.0029 $\pm$ 0.0046 & 1.189 $\pm$ 0.046 & 78.91\% $\pm$ 4.05\% & 96.03\% $\pm$ 1.46\% & 0.011 $\pm$ 0.007 \\
Banknote & Shapley k-NN & 0.9730 $\pm$ 0.0110 & 0.0004 $\pm$ 0.0009 & 1.207 $\pm$ 0.050 & 79.03\% $\pm$ 4.98\% & 96.81\% $\pm$ 1.15\% & 0.002 $\pm$ 0.004 \\
Banknote & Shapley exp. kernel & 0.9684 $\pm$ 0.0119 & 0.0005 $\pm$ 0.0012 & 1.221 $\pm$ 0.045 & 77.88\% $\pm$ 4.52\% & 95.99\% $\pm$ 1.41\% & 0.000 $\pm$ 0.000 \\
Banknote & Prepared-variables exp. kernel & 0.9681 $\pm$ 0.0114 & 0.0004 $\pm$ 0.0009 & 1.201 $\pm$ 0.044 & 79.76\% $\pm$ 4.29\% & 96.10\% $\pm$ 1.30\% & 0.000 $\pm$ 0.001 \\
\midrule

Credit & Global & 0.9453 $\pm$ 0.0033 & 0.0014 $\pm$ 0.0018 & 1.493 $\pm$ 0.014 & 50.70\% $\pm$ 1.36\% & 89.23\% $\pm$ 0.46\% & 0.000 $\pm$ 0.000 \\
Credit & Class-conditional & 0.9448 $\pm$ 0.0041 & 0.0019 $\pm$ 0.0021 & 1.709 $\pm$ 0.016 & 29.09\% $\pm$ 1.60\% & 81.01\% $\pm$ 0.94\% & 0.000 $\pm$ 0.000 \\
Credit & Shapley Regions & 0.9455 $\pm$ 0.0029 & 0.0011 $\pm$ 0.0015 & 1.520 $\pm$ 0.013 & 47.94\% $\pm$ 1.30\% & 88.66\% $\pm$ 0.44\% & 0.000 $\pm$ 0.000 \\
Credit & Shapley k-NN & 0.9566 $\pm$ 0.0028 & 0.0000 $\pm$ 0.0000 & 1.614 $\pm$ 0.017 & 38.61\% $\pm$ 1.68\% & 88.79\% $\pm$ 0.47\% & 0.000 $\pm$ 0.000 \\
Credit & Shapley exp. kernel & 0.9522 $\pm$ 0.0034 & 0.0000 $\pm$ 0.0001 & 1.541 $\pm$ 0.015 & 45.85\% $\pm$ 1.53\% & 89.58\% $\pm$ 0.49\% & 0.000 $\pm$ 0.000 \\
Credit & Prepared-variables exp. kernel & 0.9481 $\pm$ 0.0035 & 0.0006 $\pm$ 0.0011 & 1.512 $\pm$ 0.016 & 48.80\% $\pm$ 1.56\% & 89.36\% $\pm$ 0.48\% & 0.000 $\pm$ 0.000 \\
\midrule

DryBean & Global & 0.9456 $\pm$ 0.0060 & 0.0023 $\pm$ 0.0039 & 1.123 $\pm$ 0.017 & 87.71\% $\pm$ 1.21\% & 94.76\% $\pm$ 0.45\% & 0.006 $\pm$ 0.003 \\
DryBean & Class-conditional & 0.9467 $\pm$ 0.0053 & 0.0016 $\pm$ 0.0029 & 1.177 $\pm$ 0.026 & 83.39\% $\pm$ 1.66\% & 95.05\% $\pm$ 0.46\% & 0.009 $\pm$ 0.002 \\
DryBean & Shapley Regions & 0.9480 $\pm$ 0.0059 & 0.0014 $\pm$ 0.0028 & 1.276 $\pm$ 0.049 & 77.90\% $\pm$ 1.87\% & 96.71\% $\pm$ 0.50\% & 0.023 $\pm$ 0.004 \\
DryBean & Shapley k-NN & 0.9610 $\pm$ 0.0050 & 0.0001 $\pm$ 0.0003 & 1.255 $\pm$ 0.033 & 80.09\% $\pm$ 1.49\% & 96.64\% $\pm$ 0.46\% & 0.008 $\pm$ 0.002 \\
DryBean & Shapley exp. kernel & 0.9524 $\pm$ 0.0055 & 0.0005 $\pm$ 0.0019 & 1.148 $\pm$ 0.020 & 86.28\% $\pm$ 1.42\% & 95.10\% $\pm$ 0.49\% & 0.002 $\pm$ 0.001 \\
DryBean & Prepared-variables exp. kernel & 0.9472 $\pm$ 0.0059 & 0.0016 $\pm$ 0.0033 & 1.131 $\pm$ 0.018 & 87.31\% $\pm$ 1.27\% & 94.81\% $\pm$ 0.46\% & 0.005 $\pm$ 0.002 \\
\midrule

Electrical & Global & 0.9430 $\pm$ 0.0060 & 0.0038 $\pm$ 0.0038 & 1.303 $\pm$ 0.017 & 69.73\% $\pm$ 1.70\% & 91.84\% $\pm$ 0.75\% & 0.000 $\pm$ 0.000 \\
Electrical & Class-conditional & 0.9443 $\pm$ 0.0066 & 0.0032 $\pm$ 0.0039 & 1.308 $\pm$ 0.020 & 69.20\% $\pm$ 2.05\% & 91.96\% $\pm$ 0.82\% & 0.000 $\pm$ 0.000 \\
Electrical & Shapley Regions & 0.9435 $\pm$ 0.0060 & 0.0035 $\pm$ 0.0036 & 1.305 $\pm$ 0.017 & 69.45\% $\pm$ 1.66\% & 91.87\% $\pm$ 0.76\% & 0.000 $\pm$ 0.000 \\
Electrical & Shapley k-NN & 0.9544 $\pm$ 0.0054 & 0.0003 $\pm$ 0.0007 & 1.331 $\pm$ 0.014 & 66.87\% $\pm$ 1.35\% & 93.19\% $\pm$ 0.71\% & 0.000 $\pm$ 0.000 \\
Electrical & Shapley exp. kernel & 0.9430 $\pm$ 0.0060 & 0.0038 $\pm$ 0.0038 & 1.303 $\pm$ 0.016 & 69.71\% $\pm$ 1.59\% & 91.83\% $\pm$ 0.75\% & 0.000 $\pm$ 0.000 \\
Electrical & Prepared-variables exp. kernel & 0.9437 $\pm$ 0.0058 & 0.0034 $\pm$ 0.0035 & 1.306 $\pm$ 0.016 & 69.42\% $\pm$ 1.61\% & 91.90\% $\pm$ 0.74\% & 0.000 $\pm$ 0.000 \\
\midrule

HTRU2 & Global & 0.9482 $\pm$ 0.0043 & 0.0008 $\pm$ 0.0010 & 0.966 $\pm$ 0.005 & 95.31\% $\pm$ 0.41\% & 98.78\% $\pm$ 0.15\% & 0.040 $\pm$ 0.004 \\
HTRU2 & Class-conditional & 0.9500 $\pm$ 0.0054 & 0.0009 $\pm$ 0.0016 & 1.172 $\pm$ 0.053 & 80.32\% $\pm$ 4.37\% & 95.29\% $\pm$ 0.87\% & 0.012 $\pm$ 0.006 \\
HTRU2 & Shapley Regions & 0.9782 $\pm$ 0.0086 & 0.0000 $\pm$ 0.0000 & 1.075 $\pm$ 0.020 & 90.19\% $\pm$ 1.43\% & 98.87\% $\pm$ 0.17\% & 0.012 $\pm$ 0.009 \\
HTRU2 & Shapley k-NN & 0.9871 $\pm$ 0.0028 & 0.0000 $\pm$ 0.0000 & 1.109 $\pm$ 0.026 & 88.50\% $\pm$ 2.53\% & 98.87\% $\pm$ 0.17\% & 0.003 $\pm$ 0.002 \\
HTRU2 & Shapley exp. kernel & 0.9740 $\pm$ 0.0036 & 0.0000 $\pm$ 0.0000 & 1.012 $\pm$ 0.006 & 96.50\% $\pm$ 0.49\% & 98.50\% $\pm$ 0.16\% & 0.012 $\pm$ 0.003 \\
HTRU2 & Prepared-variables exp. kernel & 0.9575 $\pm$ 0.0041 & 0.0000 $\pm$ 0.0001 & 0.981 $\pm$ 0.006 & 95.91\% $\pm$ 0.52\% & 98.67\% $\pm$ 0.15\% & 0.030 $\pm$ 0.004 \\
\midrule

Letter & Global & 0.9464 $\pm$ 0.0039 & 0.0013 $\pm$ 0.0018 & 4.129 $\pm$ 0.169 & 24.80\% $\pm$ 1.22\% & 98.99\% $\pm$ 0.21\% & 0.000 $\pm$ 0.000 \\
Letter & Class-conditional & 0.9492 $\pm$ 0.0040 & 0.0005 $\pm$ 0.0009 & 4.448 $\pm$ 0.158 & 20.05\% $\pm$ 1.23\% & 98.83\% $\pm$ 0.31\% & 0.000 $\pm$ 0.000 \\
Letter & Shapley Regions & 0.9491 $\pm$ 0.0046 & 0.0007 $\pm$ 0.0012 & 5.163 $\pm$ 0.165 & 38.69\% $\pm$ 1.06\% & 97.05\% $\pm$ 0.37\% & 0.010 $\pm$ 0.003 \\
Letter & Shapley k-NN & 0.9621 $\pm$ 0.0037 & 0.0000 $\pm$ 0.0000 & 4.692 $\pm$ 0.184 & 42.79\% $\pm$ 1.08\% & 97.78\% $\pm$ 0.32\% & 0.004 $\pm$ 0.001 \\
Letter & Shapley exp. kernel & 0.9561 $\pm$ 0.0035 & 0.0000 $\pm$ 0.0001 & 4.514 $\pm$ 0.177 & 23.61\% $\pm$ 1.10\% & 99.33\% $\pm$ 0.18\% & 0.000 $\pm$ 0.000 \\
Letter & Prepared-variables exp. kernel & 0.9484 $\pm$ 0.0038 & 0.0006 $\pm$ 0.0011 & 4.180 $\pm$ 0.169 & 25.10\% $\pm$ 1.19\% & 99.07\% $\pm$ 0.20\% & 0.000 $\pm$ 0.000 \\
\midrule

Magic & Global & 0.9437 $\pm$ 0.0031 & 0.0023 $\pm$ 0.0022 & 1.422 $\pm$ 0.016 & 57.83\% $\pm$ 1.60\% & 90.27\% $\pm$ 0.34\% & 0.000 $\pm$ 0.000 \\
Magic & Class-conditional & 0.9449 $\pm$ 0.0040 & 0.0020 $\pm$ 0.0022 & 1.493 $\pm$ 0.021 & 50.74\% $\pm$ 2.11\% & 89.15\% $\pm$ 0.63\% & 0.000 $\pm$ 0.000 \\
Magic & Shapley Regions & 0.9439 $\pm$ 0.0038 & 0.0024 $\pm$ 0.0025 & 1.444 $\pm$ 0.021 & 55.14\% $\pm$ 2.10\% & 90.28\% $\pm$ 0.41\% & 0.002 $\pm$ 0.001 \\
Magic & Shapley k-NN & 0.9521 $\pm$ 0.0047 & 0.0003 $\pm$ 0.0005 & 1.496 $\pm$ 0.023 & 49.76\% $\pm$ 2.23\% & 91.00\% $\pm$ 0.60\% & 0.003 $\pm$ 0.002 \\
Magic & Shapley exp. kernel & 0.9481 $\pm$ 0.0031 & 0.0005 $\pm$ 0.0010 & 1.442 $\pm$ 0.017 & 55.82\% $\pm$ 1.65\% & 90.70\% $\pm$ 0.35\% & 0.000 $\pm$ 0.000 \\
Magic & Prepared-variables exp. kernel & 0.9452 $\pm$ 0.0033 & 0.0015 $\pm$ 0.0019 & 1.429 $\pm$ 0.017 & 57.08\% $\pm$ 1.71\% & 90.41\% $\pm$ 0.36\% & 0.000 $\pm$ 0.000 \\
\midrule

Mushroom & Global & 0.9479 $\pm$ 0.0054 & 0.0015 $\pm$ 0.0024 & 0.948 $\pm$ 0.005 & 94.84\% $\pm$ 0.54\% & 99.94\% $\pm$ 0.07\% & 0.052 $\pm$ 0.005 \\
Mushroom & Class-conditional & 0.9483 $\pm$ 0.0054 & 0.0012 $\pm$ 0.0018 & 0.949 $\pm$ 0.005 & 94.90\% $\pm$ 0.55\% & 99.93\% $\pm$ 0.08\% & 0.051 $\pm$ 0.005 \\
Mushroom & Shapley Regions & 0.9634 $\pm$ 0.0072 & 0.0000 $\pm$ 0.0000 & 0.994 $\pm$ 0.014 & 93.47\% $\pm$ 0.94\% & 99.91\% $\pm$ 0.07\% & 0.036 $\pm$ 0.007 \\
Mushroom & Shapley k-NN & 0.9761 $\pm$ 0.0055 & 0.0000 $\pm$ 0.0000 & 0.982 $\pm$ 0.009 & 97.21\% $\pm$ 0.57\% & 99.91\% $\pm$ 0.07\% & 0.023 $\pm$ 0.006 \\
Mushroom & Shapley exp. kernel & 0.9666 $\pm$ 0.0043 & 0.0000 $\pm$ 0.0001 & 0.967 $\pm$ 0.004 & 96.74\% $\pm$ 0.44\% & 99.91\% $\pm$ 0.08\% & 0.033 $\pm$ 0.004 \\
Mushroom & Prepared-variables exp. kernel & 0.9578 $\pm$ 0.0048 & 0.0001 $\pm$ 0.0005 & 0.959 $\pm$ 0.005 & 95.86\% $\pm$ 0.49\% & 99.92\% $\pm$ 0.08\% & 0.041 $\pm$ 0.005 \\
\midrule

PenDigits & Global & 0.9463 $\pm$ 0.0062 & 0.0021 $\pm$ 0.0031 & 1.322 $\pm$ 0.039 & 75.30\% $\pm$ 2.39\% & 94.12\% $\pm$ 0.57\% & 0.001 $\pm$ 0.001 \\
PenDigits & Class-conditional & 0.9474 $\pm$ 0.0055 & 0.0016 $\pm$ 0.0023 & 1.381 $\pm$ 0.046 & 70.10\% $\pm$ 2.93\% & 94.89\% $\pm$ 0.49\% & 0.006 $\pm$ 0.002 \\
PenDigits & Shapley Regions & 0.9494 $\pm$ 0.0049 & 0.0007 $\pm$ 0.0010 & 1.661 $\pm$ 0.069 & 69.70\% $\pm$ 2.16\% & 96.12\% $\pm$ 0.35\% & 0.016 $\pm$ 0.003 \\
PenDigits & Shapley k-NN & 0.9466 $\pm$ 0.0060 & 0.0020 $\pm$ 0.0028 & 1.365 $\pm$ 0.045 & 73.78\% $\pm$ 1.74\% & 96.64\% $\pm$ 0.45\% & 0.020 $\pm$ 0.004 \\
PenDigits & Shapley exp. kernel & 0.9501 $\pm$ 0.0060 & 0.0008 $\pm$ 0.0017 & 1.337 $\pm$ 0.041 & 74.54\% $\pm$ 2.45\% & 94.55\% $\pm$ 0.58\% & 0.001 $\pm$ 0.001 \\
PenDigits & Prepared-variables exp. kernel & 0.9476 $\pm$ 0.0061 & 0.0016 $\pm$ 0.0026 & 1.328 $\pm$ 0.039 & 74.98\% $\pm$ 2.37\% & 94.25\% $\pm$ 0.57\% & 0.001 $\pm$ 0.001 \\
\midrule

Phoneme & Global & 0.9466 $\pm$ 0.0092 & 0.0036 $\pm$ 0.0050 & 1.133 $\pm$ 0.034 & 86.65\% $\pm$ 3.01\% & 94.15\% $\pm$ 0.82\% & 0.001 $\pm$ 0.002 \\
Phoneme & Class-conditional & 0.9506 $\pm$ 0.0107 & 0.0028 $\pm$ 0.0040 & 1.229 $\pm$ 0.041 & 73.56\% $\pm$ 3.31\% & 96.20\% $\pm$ 0.82\% & 0.021 $\pm$ 0.007 \\
Phoneme & Shapley Regions & 0.9501 $\pm$ 0.0101 & 0.0026 $\pm$ 0.0037 & 1.279 $\pm$ 0.060 & 72.81\% $\pm$ 3.70\% & 96.70\% $\pm$ 0.88\% & 0.025 $\pm$ 0.007 \\
Phoneme & Shapley k-NN & 0.9563 $\pm$ 0.0104 & 0.0011 $\pm$ 0.0024 & 1.245 $\pm$ 0.064 & 76.88\% $\pm$ 3.76\% & 96.28\% $\pm$ 0.91\% & 0.014 $\pm$ 0.006 \\
Phoneme & Shapley exp. kernel & 0.9589 $\pm$ 0.0083 & 0.0005 $\pm$ 0.0012 & 1.186 $\pm$ 0.044 & 82.02\% $\pm$ 3.81\% & 95.21\% $\pm$ 0.84\% & 0.000 $\pm$ 0.001 \\
Phoneme & Prepared-variables exp. kernel & 0.9533 $\pm$ 0.0088 & 0.0014 $\pm$ 0.0027 & 1.165 $\pm$ 0.041 & 84.05\% $\pm$ 3.58\% & 94.65\% $\pm$ 0.86\% & 0.000 $\pm$ 0.000 \\
\midrule

Rice & Global & 0.9474 $\pm$ 0.0076 & 0.0027 $\pm$ 0.0038 & 1.080 $\pm$ 0.022 & 90.19\% $\pm$ 1.79\% & 95.16\% $\pm$ 0.67\% & 0.009 $\pm$ 0.005 \\
Rice & Class-conditional & 0.9490 $\pm$ 0.0075 & 0.0020 $\pm$ 0.0032 & 1.094 $\pm$ 0.023 & 89.30\% $\pm$ 1.96\% & 95.01\% $\pm$ 0.69\% & 0.006 $\pm$ 0.004 \\
Rice & Shapley Regions & 0.9546 $\pm$ 0.0101 & 0.0015 $\pm$ 0.0031 & 1.183 $\pm$ 0.033 & 77.13\% $\pm$ 3.17\% & 97.06\% $\pm$ 0.66\% & 0.023 $\pm$ 0.007 \\
Rice & Shapley k-NN & 0.9602 $\pm$ 0.0080 & 0.0003 $\pm$ 0.0008 & 1.200 $\pm$ 0.030 & 76.55\% $\pm$ 2.74\% & 97.04\% $\pm$ 0.62\% & 0.017 $\pm$ 0.006 \\
Rice & Shapley exp. kernel & 0.9647 $\pm$ 0.0071 & 0.0002 $\pm$ 0.0005 & 1.135 $\pm$ 0.025 & 86.46\% $\pm$ 2.51\% & 95.93\% $\pm$ 0.73\% & 0.000 $\pm$ 0.000 \\
Rice & Prepared-variables exp. kernel & 0.9571 $\pm$ 0.0070 & 0.0005 $\pm$ 0.0012 & 1.112 $\pm$ 0.023 & 88.44\% $\pm$ 2.16\% & 95.34\% $\pm$ 0.67\% & 0.002 $\pm$ 0.002 \\
\midrule

Segmentation & Global & 0.9458 $\pm$ 0.0135 & 0.0054 $\pm$ 0.0074 & 1.055 $\pm$ 0.037 & 91.29\% $\pm$ 1.98\% & 96.52\% $\pm$ 0.98\% & 0.021 $\pm$ 0.009 \\
Segmentation & Class-conditional & 0.9505 $\pm$ 0.0126 & 0.0040 $\pm$ 0.0056 & 1.731 $\pm$ 0.056 & 74.30\% $\pm$ 4.23\% & 96.86\% $\pm$ 1.04\% & 0.022 $\pm$ 0.008 \\
Segmentation & Shapley Regions & 0.9513 $\pm$ 0.0128 & 0.0036 $\pm$ 0.0064 & 1.763 $\pm$ 0.059 & 73.90\% $\pm$ 3.02\% & 97.78\% $\pm$ 0.92\% & 0.029 $\pm$ 0.010 \\
Segmentation & Shapley k-NN & 0.9664 $\pm$ 0.0119 & 0.0004 $\pm$ 0.0010 & 1.171 $\pm$ 0.054 & 85.10\% $\pm$ 3.29\% & 97.47\% $\pm$ 1.05\% & 0.008 $\pm$ 0.005 \\
Segmentation & Shapley exp. kernel & 0.9583 $\pm$ 0.0126 & 0.0014 $\pm$ 0.0033 & 1.106 $\pm$ 0.048 & 89.58\% $\pm$ 2.77\% & 96.57\% $\pm$ 1.00\% & 0.009 $\pm$ 0.006 \\
Segmentation & Prepared-variables exp. kernel & 0.9535 $\pm$ 0.0127 & 0.0025 $\pm$ 0.0047 & 1.091 $\pm$ 0.044 & 89.94\% $\pm$ 2.42\% & 96.56\% $\pm$ 0.97\% & 0.014 $\pm$ 0.007 \\
\midrule

Sensorless & Global & 0.9449 $\pm$ 0.0030 & 0.0013 $\pm$ 0.0019 & 0.946 $\pm$ 0.003 & 94.63\% $\pm$ 0.29\% & 99.85\% $\pm$ 0.02\% & 0.054 $\pm$ 0.003 \\
Sensorless & Class-conditional & 0.9457 $\pm$ 0.0027 & 0.0008 $\pm$ 0.0016 & 0.947 $\pm$ 0.003 & 94.69\% $\pm$ 0.27\% & 99.86\% $\pm$ 0.03\% & 0.053 $\pm$ 0.003 \\
Sensorless & Shapley Regions & 0.9499 $\pm$ 0.0019 & 0.0000 $\pm$ 0.0001 & 1.314 $\pm$ 0.031 & 91.07\% $\pm$ 0.41\% & 99.78\% $\pm$ 0.03\% & 0.048 $\pm$ 0.002 \\
Sensorless & Shapley k-NN & 0.9653 $\pm$ 0.0027 & 0.0000 $\pm$ 0.0000 & 0.974 $\pm$ 0.003 & 96.23\% $\pm$ 0.31\% & 99.71\% $\pm$ 0.05\% & 0.032 $\pm$ 0.003 \\
Sensorless & Shapley exp. kernel & 0.9518 $\pm$ 0.0029 & 0.0001 $\pm$ 0.0003 & 0.953 $\pm$ 0.003 & 95.33\% $\pm$ 0.28\% & 99.84\% $\pm$ 0.03\% & 0.047 $\pm$ 0.003 \\
Sensorless & Prepared-variables exp. kernel & 0.9464 $\pm$ 0.0029 & 0.0007 $\pm$ 0.0015 & 0.948 $\pm$ 0.003 & 94.78\% $\pm$ 0.29\% & 99.85\% $\pm$ 0.02\% & 0.052 $\pm$ 0.003 \\
\midrule

Spambase & Global & 0.9455 $\pm$ 0.0097 & 0.0042 $\pm$ 0.0048 & 1.062 $\pm$ 0.023 & 90.90\% $\pm$ 1.72\% & 95.57\% $\pm$ 0.62\% & 0.014 $\pm$ 0.006 \\
Spambase & Class-conditional & 0.9464 $\pm$ 0.0086 & 0.0035 $\pm$ 0.0040 & 1.079 $\pm$ 0.028 & 89.58\% $\pm$ 2.30\% & 95.45\% $\pm$ 0.66\% & 0.013 $\pm$ 0.006 \\
Spambase & Shapley Regions & 0.9463 $\pm$ 0.0095 & 0.0038 $\pm$ 0.0043 & 1.088 $\pm$ 0.023 & 87.90\% $\pm$ 2.02\% & 95.77\% $\pm$ 0.66\% & 0.016 $\pm$ 0.006 \\
Spambase & Shapley k-NN & 0.9715 $\pm$ 0.0061 & 0.0001 $\pm$ 0.0004 & 1.156 $\pm$ 0.026 & 83.92\% $\pm$ 2.55\% & 96.91\% $\pm$ 0.64\% & 0.003 $\pm$ 0.001 \\
Spambase & Shapley exp. kernel & 0.9572 $\pm$ 0.0082 & 0.0004 $\pm$ 0.0012 & 1.098 $\pm$ 0.021 & 89.39\% $\pm$ 1.77\% & 95.68\% $\pm$ 0.67\% & 0.004 $\pm$ 0.003 \\
Spambase & Prepared-variables exp. kernel & 0.9548 $\pm$ 0.0086 & 0.0007 $\pm$ 0.0018 & 1.089 $\pm$ 0.023 & 89.93\% $\pm$ 1.91\% & 95.65\% $\pm$ 0.65\% & 0.006 $\pm$ 0.004 \\
\midrule

Vehicle & Global & 0.9515 $\pm$ 0.0169 & 0.0053 $\pm$ 0.0082 & 2.313 $\pm$ 0.120 & 16.03\% $\pm$ 5.72\% & 93.11\% $\pm$ 4.34\% & 0.000 $\pm$ 0.000 \\
Vehicle & Class-conditional & 0.9617 $\pm$ 0.0185 & 0.0037 $\pm$ 0.0092 & 2.627 $\pm$ 0.093 & 11.92\% $\pm$ 3.47\% & 93.53\% $\pm$ 5.03\% & 0.000 $\pm$ 0.000 \\
Vehicle & Shapley Regions & 0.9577 $\pm$ 0.0158 & 0.0030 $\pm$ 0.0061 & 2.624 $\pm$ 0.105 & 14.45\% $\pm$ 4.32\% & 90.48\% $\pm$ 3.80\% & 0.001 $\pm$ 0.002 \\
Vehicle & Shapley k-NN & 0.9580 $\pm$ 0.0173 & 0.0031 $\pm$ 0.0073 & 2.357 $\pm$ 0.126 & 14.97\% $\pm$ 5.83\% & 93.55\% $\pm$ 4.20\% & 0.000 $\pm$ 0.000 \\
Vehicle & Shapley exp. kernel & 0.9650 $\pm$ 0.0141 & 0.0014 $\pm$ 0.0037 & 2.541 $\pm$ 0.107 & 12.12\% $\pm$ 4.84\% & 94.75\% $\pm$ 4.19\% & 0.000 $\pm$ 0.000 \\
Vehicle & Prepared-variables exp. kernel & 0.9635 $\pm$ 0.0143 & 0.0016 $\pm$ 0.0040 & 2.508 $\pm$ 0.106 & 13.14\% $\pm$ 5.07\% & 94.68\% $\pm$ 4.12\% & 0.000 $\pm$ 0.000 \\
\midrule

Wall & Global & 0.9459 $\pm$ 0.0071 & 0.0028 $\pm$ 0.0035 & 0.971 $\pm$ 0.011 & 94.73\% $\pm$ 0.91\% & 98.69\% $\pm$ 0.33\% & 0.041 $\pm$ 0.007 \\
Wall & Class-conditional & 0.9467 $\pm$ 0.0053 & 0.0019 $\pm$ 0.0024 & 1.080 $\pm$ 0.029 & 84.91\% $\pm$ 1.57\% & 98.95\% $\pm$ 0.36\% & 0.044 $\pm$ 0.005 \\
Wall & Shapley Regions & 0.9493 $\pm$ 0.0060 & 0.0013 $\pm$ 0.0021 & 1.075 $\pm$ 0.034 & 90.13\% $\pm$ 1.84\% & 98.59\% $\pm$ 0.31\% & 0.037 $\pm$ 0.006 \\
Wall & Shapley k-NN & 0.9562 $\pm$ 0.0063 & 0.0004 $\pm$ 0.0007 & 1.000 $\pm$ 0.009 & 94.54\% $\pm$ 0.95\% & 98.52\% $\pm$ 0.31\% & 0.029 $\pm$ 0.005 \\
Wall & Shapley exp. kernel & 0.9563 $\pm$ 0.0066 & 0.0002 $\pm$ 0.0005 & 0.988 $\pm$ 0.012 & 95.35\% $\pm$ 0.93\% & 98.58\% $\pm$ 0.33\% & 0.030 $\pm$ 0.006 \\
Wall & Prepared-variables exp. kernel & 0.9485 $\pm$ 0.0069 & 0.0017 $\pm$ 0.0024 & 0.976 $\pm$ 0.011 & 94.73\% $\pm$ 0.91\% & 98.68\% $\pm$ 0.34\% & 0.039 $\pm$ 0.006 \\
\midrule

Waveform & Global & 0.9448 $\pm$ 0.0096 & 0.0044 $\pm$ 0.0054 & 1.327 $\pm$ 0.028 & 67.35\% $\pm$ 2.78\% & 91.86\% $\pm$ 1.21\% & 0.000 $\pm$ 0.000 \\
Waveform & Class-conditional & 0.9458 $\pm$ 0.0096 & 0.0036 $\pm$ 0.0050 & 1.332 $\pm$ 0.025 & 66.95\% $\pm$ 2.41\% & 91.95\% $\pm$ 1.24\% & 0.000 $\pm$ 0.000 \\
Waveform & Shapley Regions & 0.9471 $\pm$ 0.0091 & 0.0031 $\pm$ 0.0047 & 1.348 $\pm$ 0.022 & 65.18\% $\pm$ 2.05\% & 92.14\% $\pm$ 1.17\% & 0.001 $\pm$ 0.002 \\
Waveform & Shapley k-NN & 0.9605 $\pm$ 0.0075 & 0.0002 $\pm$ 0.0003 & 1.377 $\pm$ 0.022 & 62.31\% $\pm$ 2.21\% & 93.75\% $\pm$ 1.05\% & 0.000 $\pm$ 0.000 \\
Waveform & Shapley exp. kernel & 0.9465 $\pm$ 0.0093 & 0.0034 $\pm$ 0.0048 & 1.335 $\pm$ 0.028 & 66.63\% $\pm$ 2.72\% & 92.03\% $\pm$ 1.19\% & 0.000 $\pm$ 0.000 \\
Waveform & Prepared-variables exp. kernel & 0.9476 $\pm$ 0.0091 & 0.0029 $\pm$ 0.0043 & 1.342 $\pm$ 0.029 & 65.94\% $\pm$ 2.82\% & 92.11\% $\pm$ 1.17\% & 0.000 $\pm$ 0.000 \\

\end{longtable}
\end{landscape}
\endgroup

\section{Toy example - a conformal set that is not a singleton}

\subsection*{Toy example - when the most probable class is not enough}

Consider the same three-class classification problem as in Appendix A:
$$
\mathcal{Y} = \{A, B, C\}.
$$

After training the classifier on $D_{\text{train}}$, suppose that the nonconformity scores associated with the true classes of the nine calibration observations are:
$$
(0.03,\; 0.05,\; 0.08,\; 0.12,\; 0.18,\; 0.25,\; 0.40,\; 2.10,\; 2.90).
$$
Thus, $n_{\text{cal}} = 9$.

Note that this score distribution is highly heterogeneous: seven scores are low (below $0.45$), whereas two scores are very high. Such a situation is realistic: the two extreme scores may come from a calibration subpopulation in which the classifier is highly confident while being wrong, for example a region of the covariate space that is poorly represented in the training data.

Now consider a new observation $x_{\text{test}}$ for which the classifier provides the probabilities:
$$
\widehat{p}(A \mid x_{\text{test}}) = 0.80, \quad \widehat{p}(B \mid x_{\text{test}}) = 0.15, \quad \widehat{p}(C \mid x_{\text{test}}) = 0.05.
$$

Ignoring the effect of $\varepsilon$, the candidate scores obtained from Equation (2) are approximately:
$$
A_{\text{prob}}(x_{\text{test}}, A) = -\log(0.80) \simeq 0.22,
$$
$$
A_{\text{prob}}(x_{\text{test}}, B) = -\log(0.15) \simeq 1.90,
$$
and
$$
A_{\text{prob}}(x_{\text{test}}, C) = -\log(0.05) \simeq 3.00.
$$

For candidate class $A$, four calibration scores are greater than or equal to $0.22$, namely:
$$
0.25,\; 0.40,\; 2.10,\; 2.90.
$$

For candidate class $B$, two calibration scores are greater than or equal to $1.90$, namely $2.10$ and $2.90$. Although the estimated probability for $B$ is low, the two extreme calibration scores make this candidate score unremarkable.

For candidate class $C$, no calibration score is greater than or equal to $3.00$. The global conformal p-values are therefore:
$$
\pi_A^{\text{global}}(x_{\text{test}}) = \frac{1 + 4}{9 + 1} = 0.50,
$$
$$
\pi_B^{\text{global}}(x_{\text{test}}) = \frac{1 + 2}{9 + 1} = 0.30,
$$
and
$$
\pi_C^{\text{global}}(x_{\text{test}}) = \frac{1 + 0}{9 + 1} = 0.10.
$$

For a risk level $\alpha = 0.10$, and with the strict inclusion rule $\pi_y^{\text{global}}(x) > \alpha$, class $C$ is excluded because its p-value is exactly equal to $\alpha$. Classes $A$ and $B$, however, are both retained:
$$
\Gamma_{0.10}^{\text{global}}(x_{\text{test}}) = \{A, B\}.
$$

This example illustrates a phenomenon that is surprising at first sight: even though class $A$ is clearly more probable than the others ($\widehat{p}(A \mid x_{\text{test}}) = 0.80$), the prediction set is not the singleton $\{A\}$. Class $B$, whose estimated probability is only $0.15$, remains compatible with the calibration data, because the presence of extreme scores in the calibration distribution makes a candidate score of $1.90$ unsurprising. Conformal prediction does not rank classes by decreasing probability up to a fixed rank: it assesses the compatibility of each candidate score with the empirical distribution of calibration scores.

The effect of the strict inclusion rule is also visible: class $C$, with a p-value exactly equal to the risk level $\alpha = 0.10$, is excluded from the set.

This behavior is precisely what localizing calibration aims to correct. If calibration were performed locally, for example in a region of the Shapley profile space containing neither of the two calibration observations with extreme scores, the p-values of classes $B$ and $C$ would drop, and the prediction set would reduce to the singleton $\{A\}$. Conversely, if the test point lay in the difficult subpopulation, global calibration would produce overly optimistic sets, whereas local calibration would remain cautious.


\section{Choice of $k$: Brier minimum and elbow methods}
\label{sec:choix-k}

In Section~\ref{sec:Calibration-knn}, the Shapley $k$-NN method is
evaluated with a number of neighbors uniformly fixed at $k = 100$ across
all datasets. This appendix examines the sensitivity of the performance of this approach to the choice of $k \in \{30, 50, 100, 150, 200\}$ and justifies this default choice. Indeed, for each dataset, the number of neighbors $k$ of the $k$-NN could be chosen from the curve of the mean multiclass Brier score as a function of $k$, following the procedure detailed below.

For each dataset, the procedure is repeated $R=30$ times, with a seed specific to each repetition $r\in\{1,\dots,R\}$. At each repetition, the data are first split in a stratified manner according to class: $60\,\%$ of the individuals form the training sample, and the remaining $40\,\%$ are set aside and are not used to choose $k$. On the training sample, a stratified $F=5$-fold cross-validation is performed. For each fold $f$, a Khiops classifier is trained on the other four folds, i.e., $80\,\%$ of the training sample, and the Shapley vectors are then computed for these training individuals and for those of fold $f$, called the validation fold. The neighbors of an individual in the validation fold are searched among the Shapley vectors of the training individuals, for all values of $k$ in the grid.

Let $\mathcal{K}=\{k_1<k_2<\dots<k_m\}$ denote the grid of tested values of $k$. For a repetition $r$ and a cross-validation fold $f$, the multiclass Brier score of a $k$-NN classifier on the $n$ individuals of the validation fold is
\begin{equation}
  B_{r,f}(k) \;=\; \frac{1}{n}\sum_{i=1}^{n}\sum_{c=1}^{C}\bigl(p_{ic}-\mathbb{1}[y_i=c]\bigr)^2 ,
\end{equation}
where $p_{ic}$ is the proportion of individuals of class $c$ among the $k$ nearest neighbors of individual $i$ (in the space of Shapley vectors). This score lies between $0$ and $2$ and is to be minimized. The analyzed curve is the average over the $F=5$ folds and then over the $R=30$ repetitions:
\begin{equation}
  \overline{B}(k) \;=\; \frac{1}{R}\sum_{r=1}^{R}\frac{1}{F}\sum_{f=1}^{F} B_{r,f}(k).
\end{equation}
Values of $k$ greater than the size of the training sample of a fold are undefined and are removed from the grid. We denote $B_j=\overline{B}(k_j)$ and $m$ the number of remaining points.

Let $j^\star$ be the index of the minimum of the mean curve, taking the smallest $k$ in case of a tie:
\begin{equation}
  j^\star=\min\bigl\{\,j : B_j=\min_{l}B_l\bigr\},\qquad k^\star=k_{j^\star}.
\end{equation}
The retained elbow method works in a coordinate system where the abscissa of $k_j$ is $x_j=\log_2 k_j$. Since the grid is roughly geometric for large values of $k$, this scale avoids over-representing small values.

%
%
We call $k_{\text{min}}$ the value of $k$ that minimizes the mean Brier score:
\begin{equation}
  k_{\text{min}} \;=\; k^\star \;=\; \operatorname*{arg\,min}_{k\in\mathcal{K}}\ \overline{B}(k).
\end{equation}


By construction, the Brier minimum gives the best value of the criterion.

\begin{figure}
    \centering
    \includegraphics[width=1\linewidth]{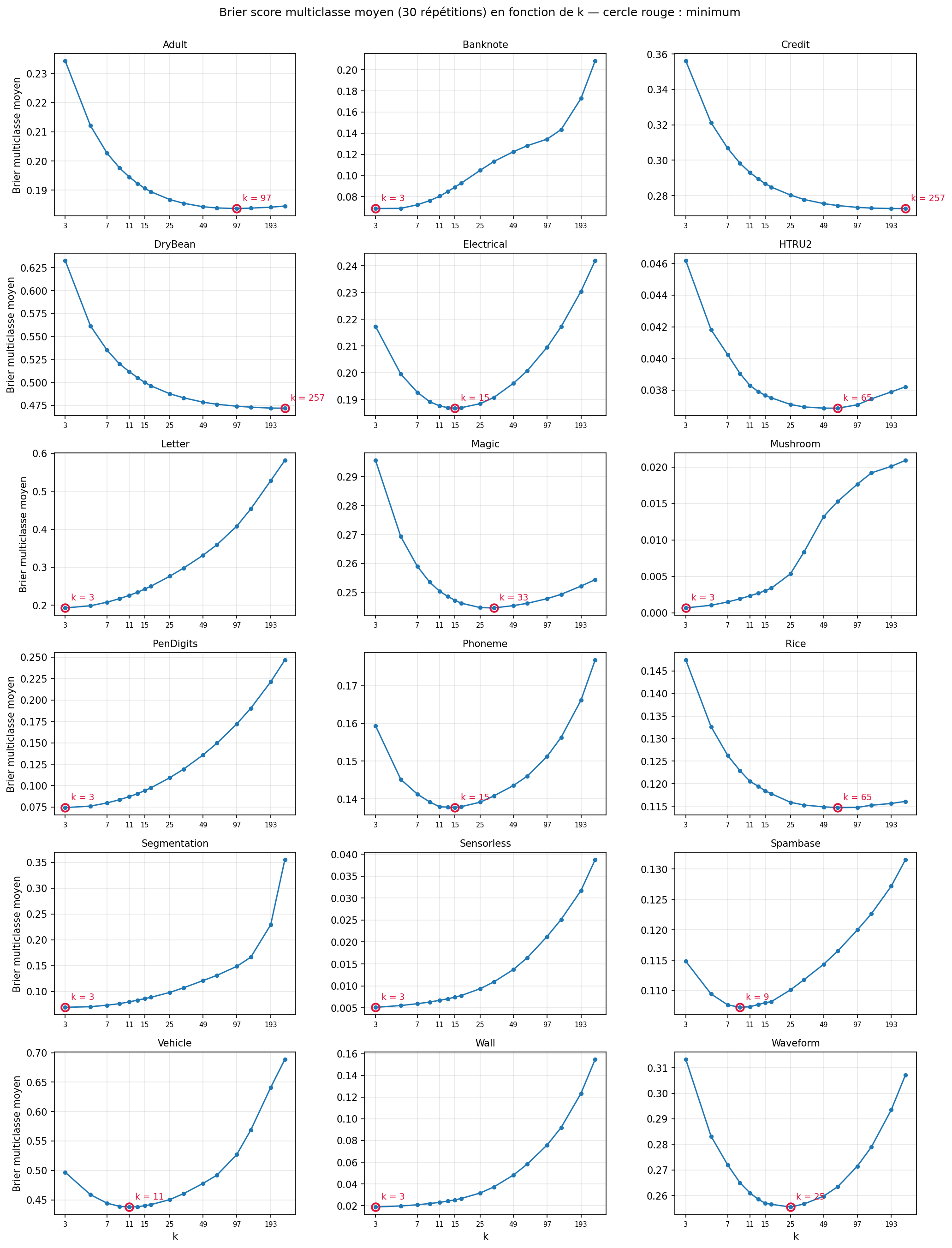}
    \caption{Value of $\overline{B}$ versus $k$ for each dataset.}
    \label{fig:placeholder}
\end{figure}

In this study, one could then choose, for each dataset, to set the value of $k$ to the maximum between $\frac{1}{\alpha}$ and $k^*$. Figure~\ref{fig:placeholder} gives the value of $k^*$ found for each dataset using the procedure described above. However, this would concern 8 cases out of 180, i.e., about 4.4\% of the experiments (see Table~\ref{tab:k_ideal_vs_alpha}). Therefore, for simplicity and ease of reading of the results, we decided to set $k=100$ for all datasets and all values of $\alpha$, thereby avoiding small values that produce noisy results and without using the whole calibration set.

\begin{table}[htbp]
  \centering
  \caption{Cases where the ideal $k$ of the dataset exceeds $\lceil 1/\alpha \rceil$
  (8 cases out of 180, i.e., 4.4\,\%).}
  \label{tab:k_ideal_vs_alpha}
  \begin{tabular}{lclc}
    \toprule
    Dataset & Ideal $k$ & $\alpha$ such that ideal $k > \lceil 1/\alpha \rceil$ & Number of cases \\
    \midrule
    Credit  & 15 & 0.08 ; 0.09 ; 0.10 & 3 \\
    DryBean & 13 & 0.09 ; 0.10          & 2 \\
    Adult   & 11 & 0.10                   & 1 \\
    HTRU2   & 11 & 0.10                   & 1 \\
    Rice    & 11 & 0.10                   & 1 \\
    \midrule
    Total   &    &                          & 8 \\
    \bottomrule
  \end{tabular}
\end{table}

Overall, the results show that the Shapley $k$-NN method
remains robust over a wide range of values of $k$ and confirm that the
uniform choice $k = 100$ is a balanced compromise between local
adaptation (preserving the efficiency gain on strongly heterogeneous structures such as \textit{Adult} and \textit{Bank}) and the statistical regularity of the prediction sets.

\end{document}